\documentclass[letterpaper,journal]{IEEEtran}
\usepackage{amsmath,amsfonts}
\usepackage{algorithmic}
\usepackage{algorithm}
\usepackage{array}
\usepackage[caption=false,font=normalsize,labelfont=sf,textfont=sf]{subfig}
\usepackage{textcomp}
\usepackage{hyperref}
\usepackage{url}
\usepackage{verbatim}
\usepackage{graphicx}
\usepackage{subcaption}
\usepackage{tabularx}

\usepackage{cite}
\usepackage{xcolor}
\usepackage{tikz}
\usetikzlibrary{arrows.meta, positioning, calc, decorations.pathmorphing, patterns.meta}
\usepackage{cuted}
\usepackage{capt-of}

\begin{document}

\title{Fully Physics-Informed Neural Operator Learning for Inverse Helmholtz Scattering with Geometry Encoding}

\author{Rodolphe Barlogis,
        Ferhat Tamssaouet,
        Quentin Falcoz,
        and Stéphane Grieu%
\thanks{Rodolphe Barlogis, Quentin Falcoz, and Stéphane Grieu are with PROMES-CNRS, Université Perpignan Via Domitia (UPVD), Perpignan, France.}%
\thanks{Ferhat Tamssaouet is with LAAS-CNRS, Université de Toulouse (UT), Toulouse, France.}%
}


\maketitle

\begin{abstract}
This work relies solely on the physics-informed learning paradigm to train a surrogate model for a classical 2D wave scattering problem and then use this differentiable model to solve the corresponding inverse problem. The test case proposed is a Helmholtz equation defined on a 2D square domain with two scatterers with given geometry. A method developed in previous works is used to encode the geometry and smoothly enforce the homogeneous Neumann boundary condition along their contours. A neural operator is trained to learn the mapping from scatterer configurations to the scattered wavefield over a continuous space of admissible geometries. The differentiability of the learned operator is exploited to solve the inverse problem with gradient descent optimization of the geometry encodings. It is evaluated on different geometries of scatterer that can have any positions on the domain, geometries seen during training or unseen geometries: scatterer of circular shape and arbitrary radius and scatterer with random contours but that remain smooth for different noise levels. The proposed method is purely physics-informed and requires no training data; data generated by the finite element method serves solely as a reference baseline.
\end{abstract}


\section{Introduction}

Inverse wave problems arise in different branches of the literature and engineering fields, including geophysics and non-destructive testing (NDT). Although these applications differ in scale and in the nature of medium of interest, what serves in seismology can also be employed in NDT. The parameters of physical models are generally estimated by minimizing the discrepancy between measured and simulated wavefields. Historically, these simulations have mostly relied on the finite element method and cousin methods or ray tracing. More recently, an increasingly rich toolbox for machine learning has emerged independently, offering methods and techniques that can serve simulation with the promise of faster delivering.

In this work, the physics-informed neural network (PINN) paradigm is used to train a neural operator that learns the forward wave scattering problem over a continuous family of geometrical configurations. Once trained, this operator provides a computationally inexpensive surrogate model whose outputs are differentiable with respect to the geometrical parameters through automatic differentiation. This differentiability enables optimization based on gradient descent of the scatterer geometries. The present study investigates the use of a training method previously developed for physics-informed neural operator for inverse wave scattering. This method smoothly imposes the scatterer boundary conditions and requires no training data.

The paper is organized as follows. First, the wave inverse problem is formally introduced in  \ref{sec:background}, along with the specific physical configuration considered to illustrate our approach. The following section \ref{sec:methodology} presents the methodology used to train the neural operator within the physics-informed learning paradigm. The results section \ref{sec:results} then evaluates the model on both the forward and inverse problems. Finally, a related work section \ref{sec:related_work} positions the present study within the existing literature, before concluding with a discussion of future perspectives \ref{sec:conclusion_perspectives}.

\section{Background and problem statement} \label{sec:background}

From a numerical perspective, Full Waveform Inversion (FWI) consists of estimating the unknown medium parameters by minimizing the discrepancy between measured and simulated wavefields. The objective is therefore to find the model that best reproduces the observed solution, either at specific measurement points or over the entire domain. This can be written as: 
\begin{equation}
    m^{\star}
    =
    \arg\min_{m}
    \frac{1}{2}
    \left\|
        u(m) - u_{\mathrm{obs}}
    \right\|_{2}^{2},
\end{equation}
where $m$ denotes the unknown medium parameters, $u(m)$ the simulated wavefield, and $u_{\mathrm{obs}}$ the measured wavefield.

\noindent Classically, inverse wave problems were mainly addressed through physics model iterative optimization. This approach estimates the medium parameters by minimizing the mismatch between measured and simulated wavefields, usually using adjoint-state gradients. Although physically consistent and requiring no training, these methods are computationally expensive. % and sensitive to the initial model.

\noindent To overcome this computational cost, we propose to leverage machine learning paradigm, trading an initial training effort for significantly faster inference, possibly at the expense of some accuracy. In particular, we adopt a physics-informed approach, in which the governing equations are incorporated into the learning process to guide the model toward physically consistent solutions. A more detailed discussion of existing approaches and the positioning of the present work is provided in Section~\ref{sec:related_work}. Before introducing the proposed methodology, we now describe the wave scattering problem considered in this study.

% \smallbreak
\subsection{Forward scattering problem}
% \subsection{Problem statement}

\noindent A linear Helmholtz equation is considered, the total wave field $W$ is decomposed into an incident field $W^{\mathrm{inc}}$ and a scattered field $W^{\mathrm{s}}$ just as described in Fig.~\ref{Fig:domain_representation_methodo} :
\begin{equation}
    W = W^{\mathrm{inc}} + W^{\mathrm{s}}.
\end{equation}

\noindent The incident field is chosen as a plane wave,
\begin{equation}
    W^{\mathrm{inc}}(\mathbf{x})
    =
    \left|W^{\mathrm{inc}}\right|
    \exp\left(
        \mathrm{i}\ k_0\ \mathbf{d}\cdot\mathbf{x}
    \right),
\end{equation}

\noindent where $\left|W^{\mathrm{inc}}\right|$ denotes the incident wave amplitude, $k_0$ is the wavenumber in the background medium, and $\mathbf{d}$ is the unit propagation direction.

\noindent The obstacle or scatterer $\Omega_1$ is modeled as a rigid void included in the propagation domain $\Omega_0$. Consequently, no wave is transmitted through its boundary $\Gamma=\partial\Omega_1$, everything is reflected, and the total field satisfies a homogeneous Neumann condition on $\Gamma$. The scattering problem is therefore written as
\begin{equation}
\begin{cases}
    \Delta W^{\mathrm{s}} + k_0^2 W^{\mathrm{s}} = 0,
    & \text{in }
    \Omega_0
    \setminus
    \left(
        \overline{\Omega_1}
        \cup
        \overline{\Omega_2}
    \right), \\[1mm]
    \displaystyle
    \frac{\partial}{\partial n_1}
    \left(
        W^{\mathrm{inc}} + W^{\mathrm{s}}
    \right)
    = 0,
    & \text{on } \Gamma_1 = \partial\Omega_1, \\[2mm]
    \displaystyle
    \frac{\partial}{\partial n_2}
    \left(
        W^{\mathrm{inc}} + W^{\mathrm{s}}
    \right)
    = 0,
    & \text{on } \Gamma_2 = \partial\Omega_2.
\end{cases}
\label{eq:forward_problem}
\end{equation}

\noindent Finally, a first order absorbing boundary condition is imposed on the outer boundary $\partial\Omega_0$ to avoid outgoing waves being reflected:
\begin{equation}
    \frac{\partial W^{\mathrm{s}}}{\partial n}
    - \mathrm{i} k_0 W^{\mathrm{s}}
    = 0,
    \qquad \text{on } \partial\Omega_0.
\end{equation}

\noindent These are the residuals, split in imaginary and real parts, that are penalized to guide the training.

\subsection{Inverse scattering problem}
\label{sec:inverse_problem}

\noindent The inverse problem consists in recovering the scatterer 
geometry from partial observations of the resulting wavefield.

\noindent In the present study, the background medium, the 
incident field and the nature of the boundary conditions 
are assumed to be known. The unknowns are the geometries 
and positions of the two scatterers $\Omega_1$ and $\Omega_2$. 
Only the total wavefield is available at a finite 
set of measurement points.

\noindent The objective is therefore to identify a scatterer 
configuration that is consistent with these observations.

\section{The methodology} \label{sec:methodology}

\begin{strip}
\centering
%\captionsetup{type=figure, justification=centering, singlelinecheck=false}

\resizebox{0.85\textwidth}{!}{%
\begin{tikzpicture}[
    node distance=1.3cm and 1.7cm,
    box/.style={
        rectangle,
        draw=black,
        thick,
        minimum width=3.6cm,
        minimum height=1.25cm,
        align=center,
        fill=gray!8,
        font=\small\bfseries
    },
    pdebox/.style={
        rectangle,
        draw=black,
        thick,
        minimum width=4.4cm,
        minimum height=1.55cm,
        align=center,
        fill=gray!8,
        font=\small\bfseries
    },
    updatebox/.style={
        rectangle,
        draw=black,
        thick,
        minimum width=4.4cm,
        minimum height=1.35cm,
        align=center,
        fill=gray!8,
        font=\small\bfseries
    },
    stopbox/.style={
        rectangle,
        rounded corners,
        draw=black,
        thick,
        minimum width=2.5cm,
        minimum height=0.9cm,
        align=center,
        fill=gray!8,
        font=\small\bfseries
    },
    arrow/.style={
        -{Stealth[length=3mm]},
        thick,
        draw=black
    },
    labelstyle/.style={
        font=\small\bfseries,
        text=black,
        align=center
    }
]

% Nodes
\node[box] (theta) {
    Geometry parameters $\theta$\\
    {\normalfont(candidate defect)}
};

\node[pdebox, right=of theta] (pinn) {
    Forward PINN model\\
    elastic PDE + boundary\\
    conditions
};

\node[box, right=of pinn] (field) {
    Predicted wave\\
    field
};

\node[box, below=of field] (misfit) {
    Misfit with\\
    measurement /\\
    target geometry
};

\node[updatebox, left=of misfit] (update) {
    Update geometry\\
    parameters $\theta$
};

\node[stopbox, right=1.2cm of misfit] (stop) {
    Stop
};

% Forward arrows
\draw[arrow] (theta) -- (pinn);
\draw[arrow] (pinn) -- (field);

% Inverse loop arrows
\draw[arrow] (field) -- (misfit);

\draw[arrow] (misfit) -- node[above, font=\scriptsize\bfseries] {not converged} (update);

% Stopping arrow
\draw[arrow] (misfit) -- node[above, font=\scriptsize\bfseries] {converged} (stop);

% Feedback arrow
\draw[arrow] (update.west) -- ++(-1.55,0) -| (theta.south);

% Forward problem label + directional arrow
\node[labelstyle, above=0.25cm of pinn] (forwardlabel) {Forward problem};
\draw[arrow] 
    ([yshift=-0.08cm,xshift=-1.0cm]forwardlabel.south) 
    -- 
    ([yshift=-0.08cm,xshift=1.0cm]forwardlabel.south);

% Inverse problem label + directional arrow
\node[labelstyle, above=0.25cm of update] (inverselabel) {Inverse problem};
\draw[arrow] 
    ([yshift=-0.08cm,xshift=1.0cm]inverselabel.south) 
    -- 
    ([yshift=-0.08cm,xshift=-1.0cm]inverselabel.south);

\end{tikzpicture}
}

\refstepcounter{figure}
{\footnotesize
Fig.~\thefigure. Schematic representation of the forward model used in a loop to solve an inverse problem.
\par}
\label{fig:forward_inverse_scheme}
\end{strip} 

The overall principle of the proposed methodology 
is illustrated in Fig.~\ref{fig:forward_inverse_scheme}. A surrogate model is built for the scalar Helmholtz equation in 2D described by Eq.~\ref{eq:forward_problem}. The training phase uses no data generated with FEM only the physics equations. Once trained, the differentiability of the model enables input optimization through gradient descent and therefore enables proposing an inverse problem solution.

\subsection{The forward problem} \label{subsec:forward_problem}

\begin{figure}[t]
    \centering
    \includegraphics[width=0.8\linewidth]{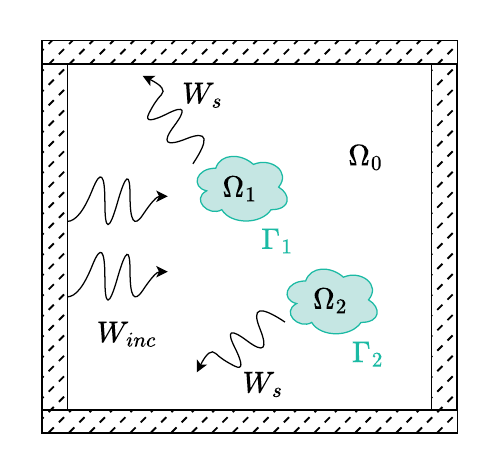}
    \caption{2D Domain with inclusion and absorbing outer borders. The arrows highlight the incident wave field $W_{inc}$ and the scattered field $W_{s}$}
    \label{Fig:domain_representation_methodo}
\end{figure}

\noindent In this section, we apply the methodology established in previous work \cite{barlogisLearningHelmholtzEquation2026} where the DeepONet framework is used to learn the operator that maps the problem geometry to the solution of the Helmholtz equation. The trunk network takes the spatial coordinates of the domain as input, while the branch network encodes the geometries of the inclusions. Details of the learning architecture are provided in the Appendix \ref{deeponet_appendix}. Here, however, we consider two scatterers in a 2D square domain described in Fig.~\ref{Fig:domain_representation_methodo}, in order to show that the model is able to capture the interactions between them.

\paragraph{Introducing a radial level-set function $\phi$}

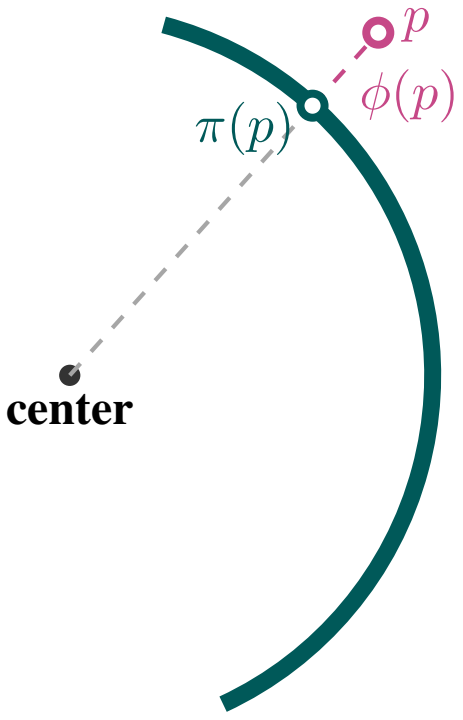
\begin{figure}[htbp]
\centering

\begin{tikzpicture}[
    >=Latex,
    every node/.style={font=\small},
    boundary/.style={
        line width=3.2pt,
        teal!70!black
    },
    projpoint/.style={
        circle,
        draw=teal!70!black,
        fill=white,
        line width=1.5pt,
        inner sep=1.6pt
    },
    ppoint/.style={
        circle,
        draw=magenta!80!black,
        fill=white,
        line width=1.5pt,
        inner sep=1.6pt
    },
    radial/.style={
        dashed,
        gray!70,
        thick
    },
    distline/.style={
        dashed,
        magenta!80!black,
        thick
    }
]

% -------------------------------------------------
% Fixed bounding box to preserve visual centering
% -------------------------------------------------
\path[use as bounding box]
    (-0.5,-2.25) rectangle (3.25,2.55);

% -------------------------------------------------
% Parameters
% -------------------------------------------------
\def\R{2.4}
\def\angle{48}
\def\dist{0.65}

% -------------------------------------------------
% Coordinates
% -------------------------------------------------
\coordinate (C) at (0,0);
\coordinate (Pi) at (\angle:\R);
\coordinate (P) at (\angle:{\R+\dist});

% -------------------------------------------------
% Curved boundary
% -------------------------------------------------
\draw[boundary]
    (75:\R)
    arc[
        start angle=75,
        end angle=-65,
        radius=\R
    ];

% -------------------------------------------------
% Center and radial projection line
% -------------------------------------------------
\fill[black!80] (C) circle (2pt);

\node[below] at (C)
    {\textbf{center}};

\draw[radial]
    (C) -- (Pi);

% -------------------------------------------------
% Distance from projection to p
% -------------------------------------------------
\draw[distline]
    (Pi) -- (P);

% -------------------------------------------------
% Projection point and external point
% -------------------------------------------------
\node[projpoint] at (Pi) {};

\node[ppoint] at (P) {};

% -------------------------------------------------
% Labels
% -------------------------------------------------
\node[
    teal!70!black,
    font=\bfseries
]
at ($(Pi)+(-0.45,-0.15)$)
    {$\pi(p)$};

\node[
    magenta!80!black,
    font=\bfseries
]
at ($(P)+(0.25,0.05)$)
    {$p$};

\node[
    magenta!80!black,
    font=\bfseries
]
at ($(Pi)!0.55!(P)+(0.40,-0.20)$)
    {$\phi(p)$};

\end{tikzpicture}

\caption{$\phi(p)$ denotes the radial distance between a point $p$
and its projection $\pi(p)$ on a curved boundary.}

\label{fig:radial_distance_projection}

\end{figure}

\begin{figure}[t]
    \centering
    \includegraphics[width=0.8\linewidth]{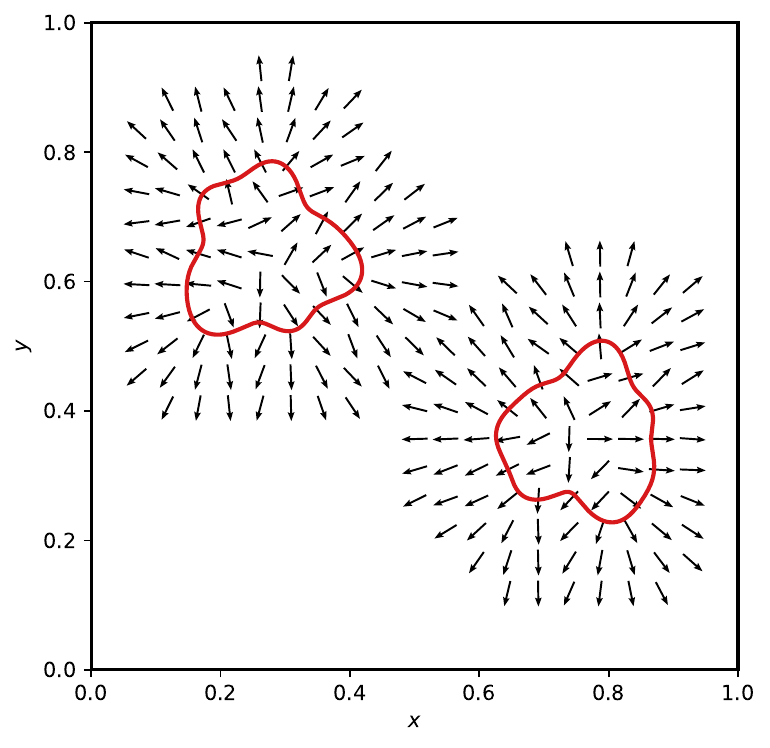}
    \caption{Gradient of the radial level-set function.}
    \label{Fig:phi_direction}
\end{figure}

$\phi$ described in the Fig.~\ref{fig:radial_distance_projection} represents the signed radial difference between a point and the inclusion boundary along the ray from the inclusion center. It is for the sake of simplicity, it could have been the shortest Euclidean distance but it is harder to implement. It serves two purposes~: several points evaluated on the domain enable encoding the geometry. The number of points required to encode the geometry with this radial level-set function depends on the dimension of the admissible shape space. It also makes it possible to retrieve the normal that is needed to impose the boundary condition. Indeed, it turns out that the gradient of this level-set function $\nabla \phi$ gives the normal at the projection of point $p$ on the boundary $\pi(p)$. It is illustrated in Fig.~\ref{Fig:phi_direction}. On each inclusion boundary, the unit normal is recovered as follows: 
\begin{equation}
\mathbf{n}_j
=
-\frac{\nabla \phi_j}{\lVert \nabla \phi_j \rVert}.
\end{equation}

where $\mathbf{n}_j$ is the unit normal vector to the 
boundary of the $j$-th scatterer, $\nabla \phi_j$ is 
the spatial gradient of the level-set function 
$\phi_j$, and $\lVert \nabla \phi_j \rVert$ is its 
Euclidean norm.

\bigbreak
\paragraph{Imposing a diffuse boundary thanks to the $\phi$ level-set function}

\begin{figure}[htbp]
\centering
\resizebox{\columnwidth}{!}{%
\begin{tikzpicture}[
  >=Latex,
  font=\sffamily,
  domainbox/.style={draw=black,line width=1.0pt,rounded corners=1.2pt},
  interface/.style={draw=black,line width=1.05pt},
  diffuse/.style={draw=black!55,line width=0.7pt,dash pattern=on 3pt off 2pt},
  callout/.style={draw=black!70,line width=0.6pt,-{Latex[length=2.1mm,width=1.4mm]}},
  label/.style={font=\sffamily\small,align=center,text=black!85},
]

\def\xmin{1.1}
\def\xmax{7.3}
\def\R{0.90}
\def\Rin{0.64}
\def\Rout{1.16}
\coordinate (C) at (4.2,2.20);

% Elastic domain
\draw[domainbox] (\xmin,0.60) rectangle (\xmax,3.80);

% Soft material and smooth material transition
\fill[black!24] (C) circle (\Rin);
\foreach \i in {0,...,59}{
  \pgfmathsetmacro{\rinner}{\Rin+(\Rout-\Rin)*\i/60}
  \pgfmathsetmacro{\router}{\Rin+(\Rout-\Rin)*(\i+1)/60}
  \pgfmathsetmacro{\graylevel}{24*(1-(\i+0.5)/60)}
  \path[fill=black!\graylevel,draw=none,even odd rule]
    (C) circle[radius=\router]
    (C) circle[radius=\rinner];
}

% Nominal interface and visual limits of the diffuse transition
\draw[interface] (C) circle (\R);
\draw[diffuse] (C) circle (\Rin);
\draw[diffuse] (C) circle (\Rout);

% Left-side annotations
\node[label,anchor=east] (transitionlabel) at (0.48,3.10)
  {diffuse material transition};
\draw[callout] (transitionlabel.east) to[out=0,in=155]
  ($(C)+(130:1.02)$);

\node[label,anchor=east] (nominalinterface) at (0.48,2.05)
  {nominal interface $\phi=0$};
\draw[callout] (nominalinterface.east) to[out=0,in=185]
  ($(C)+(178:\R)$);

\node[label,anchor=east] (softlabel) at (0.48,1.05)
  {soft material};
\draw[callout] (softlabel.east) to[out=0,in=210]
  ($(C)+(220:0.48)$);

% Elastic-domain annotation
\node[label,anchor=west] (omegalabel) at (7.90,2.20)
  {elastic domain $\Omega$};
\draw[callout]
  (omegalabel.west)
  .. controls +(-0.65,0) and +(0.55,0.25) .. (6.55,2.55);

\end{tikzpicture}%
}
\caption{Schematic representation of the soft material model as an approximation of the traction-free boundary.}
\label{fig:soft_material}
\end{figure}
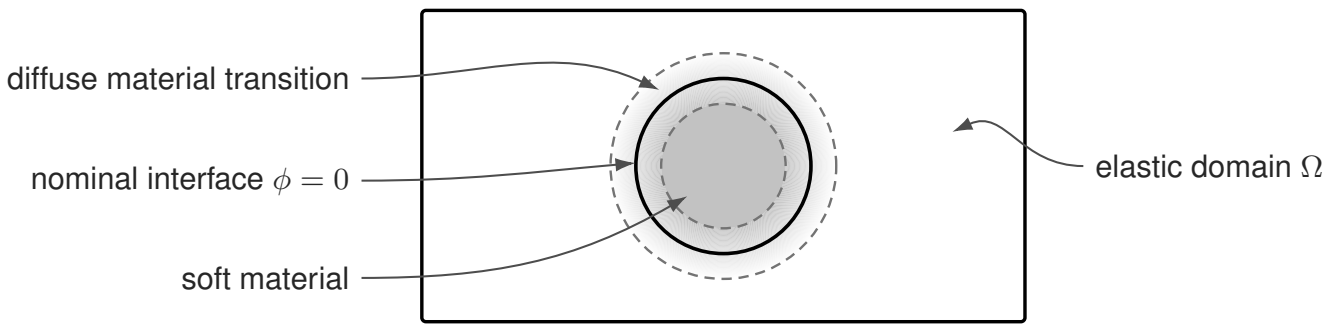

The condition is not enforced only on the exact inclusion boundaries $\Gamma_1$ and $\Gamma_2$. The training process seems not capable of handling such an abrupt transition between the inclusion and the rest of the domain. Instead, the inclusions are represented through fictitious (ersatz) smooth material coefficients defined from the signed level-set functions $\phi_1$ and $\phi_2$.
\smallbreak

\noindent For each inclusion $j=1,2$, we define a smooth exterior indicator
\begin{equation}
H_{\varepsilon}(\phi_j)
=
\frac{1}{2}
\left(
1+\tanh\left(\frac{\phi_j(\mathbf{x};c)}{\varepsilon}\right)
\right),
\end{equation}
where $\varepsilon$ controls the thickness of the ersatz transition layer.
The exterior indicator for the configuration with two inclusions is then
\begin{equation}
H_{\mathrm{ext}}(\mathbf{x};c)
=
H_{\varepsilon}(\phi_1(\mathbf{x};c))
H_{\varepsilon}(\phi_2(\mathbf{x};c)).
\end{equation}

\noindent The effective coefficients are interpolated between a "normal" material and an extremely soft material for the inclusion that act as a hole described in Fig~\ref{fig:soft_material}. Here, $\mu$ denotes the shear modulus and $\rho$ the mass density, both hide behind the wavenumber $k=\omega\sqrt{\rho/\mu}$ in the scalar Helmholtz equation. There are $\mu_{\min}$ and $\rho_{\min}$ that are chosen to be the residual values of the shear modulus and mass density inside the inclusion. They are close to 0. Therefore the effective coefficients are defined as:

\begin{equation}
\mu_{\mathrm{eff}}(\mathbf{x};c)
=
\mu_{\min}
+
(\mu_1-\mu_{\min})H_{\mathrm{ext}}(\mathbf{x};c),
\end{equation}
\begin{equation}
\rho_{\mathrm{eff}}(\mathbf{x};c)
=
\rho_{\min}
+
(\rho_1-\rho_{\min})H_{\mathrm{ext}}(\mathbf{x};c).
\end{equation}

\noindent Thus, outside the inclusions, $H_{\mathrm{ext}}\simeq 1$ and the material parameters are close to $(\mu_1,\rho_1)$. Inside an inclusion, $H_{\mathrm{ext}}\simeq 0$ and the parameters are reduced to $(\mu_{\min},\rho_{\min})$. The boundary effect is therefore introduced through a smooth transition of the PDE coefficients rather than through an explicit boundary residual.

\noindent Instead of the equations exposed in Eq.~\ref{eq:forward_problem} the governing equation imposed in the full rectangular domain becomes (with $W = W^{\mathrm{inc}} + W^{\mathrm{s}}$):
\begin{equation}
\nabla\cdot
\left(
\mu_{\mathrm{eff}} \nabla W
\right)
+
\rho_{\mathrm{eff}}\omega^2 W
=
0.
\label{eq:equation_all_domain}
\end{equation}

\smallbreak

\noindent This diffuse formulation enforces the boundary conditions around each inclusion. It enables the network to learn an interpolation between the border and the rest of the domain. It is less abrupt than a strict boundary condition. Besides it removes two losses (as $W$ has a real and an imaginary part) to be optimized, making the training easier. This has already been tested in another work dedicated to static mechanics \cite{barlogisLearningPhysicsInformedSurrogate2026}.

\bigbreak
\paragraph{Evaluate the $\phi$ function to encode the geometry}

The radial level-set function $\phi$ is sampled as described in figure \ref{fig:radial_distance_projection} over a grid of points. It means that the level-set function is evaluated for each inclusion at those points $\{q_m\}_{m=1}^{M}$:
$z_j = (\phi_j(q_1),\ldots,\phi_j(q_M))$. Those are concatenated to serve as the input of the branch part. This way of encoding the domain geometry has already been described in previous work \cite{barlogisLearningHelmholtzEquation2026}.

\bigbreak
\paragraph{The surrogate learns a solution operator over a continuous geometry space}

The model is trained of on a continuum of geometries, not on a finite list of fixed inclusions configurations. It means that each colocations point at which the equation \ref{eq:equation_all_domain} need to be enforced is associated with a geometric configuration. Each point carries specific geometry information.

\subsection{Surrogate inverse problem formulation}

Once trained, the DeepONet surrogate model can be seen as a composition of functions, those functions being all differentiable: 
\begin{equation}
W_{\vartheta}(x;z)
=
\left(
f_{n\vartheta}
\circ
f_{(n-1)\vartheta}
\circ
\cdots
\circ
f_{0\vartheta}
\right)(x,z),
\label{eq:network_composition}
\end{equation}
where \(x\) denotes a spatial point given as input to the trunk network, and \(z\) denotes the geometric input associated with the branch network. The quantity \(W_{\vartheta}\) is the predicted complex Helmholtz field, and \(\vartheta\) denotes the trained network parameters; these are fixed after training.

\noindent The inverse problem is formulated as an optimization problem in the input space of the branch network. Only the geometric representation at the branch input is updated. Those are the variables to be optimized.

\noindent As said earlier, for each inclusion \(j=1,2\), the geometry is encoded by values of the level-set function $\phi$ at a fixed set of $M$ points $\{q_m\}_{m=1}^{M}$:
$z_j = (\phi_j(q_1),\ldots,\phi_j(q_M))$. The full branch variable is therefore the concatenation of this encoding for each inclusion and the center coordinates of each inclusion as it is described in appendix \ref{deeponet_appendix}. \\
The available observations are given at a finite set of measurement points:
\[
\left\{x_i\right\}_{i=1}^{N}.
\]
In the experiments considered here, the observed quantity is the squared magnitude of the total Helmholtz field obtained with FEM simulation,
\[
y_i = \left|W_{\mathrm{obs}}(x_i)\right|^2.
\]
The inverse problem then consists in finding a branch vector \(z^\star\) such that the geometry encoded by \(z^\star\) best explains the measurements:
\begin{equation}
z^\star
=
\operatorname*{arg\,min}_{z}
\sum_{i=1}^{N}
\left(
\left|W_{\theta}(x_i;z)\right|^2
-
y_i
\right)^2
+
\lambda R(z).
\label{eq:inverse_optimization}
\end{equation}

\noindent The regularization term \(R(z)\) is used to keep the optimized branch input consistent with a possible geometry. Automatic differentiation is performed with respect to the branch input \(z\)

\noindent For solving the inverse problem, this approach uses the differentiability of the surrogate model and automatic differentiation is performed with respect to the branch input \(z\),
\begin{equation}
z^{(k+1)}
=
z^{(k)}
-
\eta \nabla_z \mathcal{L}\left(z^{(k)}\right),
\label{eq:gradient_descent}
\end{equation}
where \(\eta>0\) is the learning rate and \(k\) denotes the optimization iteration.

\section{Results} \label{sec:results}

\subsection{The forward problem}

As a proof of concept, we consider a simple configuration in which the same inclusion is repeated twice in the domain. The contour of each inclusion is defined by the following equations.
\begin{equation}
\begin{aligned}
R(\theta)
&=
r_0
\Big[
1
+ 0.08\cos(2\theta)
- 0.23\cos(3\theta)
- 0.11\cos(5\theta)
\Big],
\\
x_j(\theta)
&=
c_{j,x} + R(\theta)\cos\theta,
\\
y_j(\theta)
&=
c_{j,y} + R(\theta)\sin\theta,
\end{aligned}
\label{eq:polarEquation}
\end{equation}

\noindent The inclusions are symmetric with respect to the x axis. What distinguishes them within the domain is the position of their center. The complexity of the scatterer is deliberately limited in order to facilitate the learning process, while its contour is chosen so as to promote scattering in multiple directions and interactions between the two inclusions in the domain.

\noindent For $\theta \in [0,2\pi]$, the boundary of inclusion $j$ is described by Eq.~\eqref{eq:polarEquation}. The corresponding level-set function used in the code is
\begin{equation}
\begin{gathered}
\phi_j(x,y;c_j)
=
r_j - R(\theta_j),
\\[1mm]
r_j
=
\sqrt{(x-c_{j,x})^2 + (y-c_{j,y})^2},
\\[1mm]
\theta_j
=
\operatorname{atan2}
\left(
y-c_{j,y},
x-c_{j,x}
\right).
\end{gathered}
\end{equation}

\noindent Such a smooth parametric representation of the inclusion contours is convenient for computing the gradient of ($\phi$).

\noindent The inclusion geometry features both concave and convex regions, with the aim of promoting generalization to other shapes. However, the geometric diversity remains limited, as the same inclusion shapes are used, only their positions change.

\noindent The model was evaluated on 50 randomly sampled configurations with two inclusions. These configurations were not restricted to the fixed geometries used for visualization, but were drawn from the continuous admissible range of inclusion centers under the constraint avoiding overlap. For each configuration, an independent FEM reference solution was computed, and the surrogate was evaluated at the same FEM nodes.

\noindent Table~\ref{tab:random_forward_errors} reports relative \(L^2\) errors for the total field \(W\). The mean error on the complex field is \(7.21\times 10^{-2}\), while the mean error on the amplitude \(|W|\) is lower, equal to \(5.29\times 10^{-2}\). The maximum amplitude error over the 50 configurations remains below \(8.50\times 10^{-2}\), whereas the maximum complex-field error is \(1.16\times 10^{-1}\). The global complex field and amplitude errors remain of order \(10^{-2}\) to \(10^{-1}\). These results show that the learned operators gives an accurate approximation of the total wavefield, this can also be seen qualitatively.  Note, however, that this is the error on the total field, which may hide larger discrepancies in the scattered field. It is nevertheless the total field that is measurable in practice.  This shows the trade-off done between accuracy and low inference cost and differentiability compared with finite element simulation.

\begin{table}[ht]
\centering
\begin{tabular}{lccc}
\hline
Quantity & Mean & Min & Max \\
\hline
Complex field & $7.21 \times 10^{-2}$ & $3.07 \times 10^{-2}$ & $1.16 \times 10^{-1}$ \\
Amplitude & $5.29 \times 10^{-2}$ & $2.26 \times 10^{-2}$ & $8.50 \times 10^{-2}$ \\
Real part & $7.04 \times 10^{-2}$ & $2.27 \times 10^{-2}$ & $2.33 \times 10^{-1}$ \\
Imaginary part & $7.30 \times 10^{-2}$ & $2.28 \times 10^{-2}$ & $2.12 \times 10^{-1}$ \\
\hline
\end{tabular}
\caption{Relative $L^2$ errors for the total field $W$ over 50 random configurations.}
\label{tab:random_forward_errors}
\end{table}

\begin{figure}[t]
    \centering
    \includegraphics[width=0.8\linewidth]{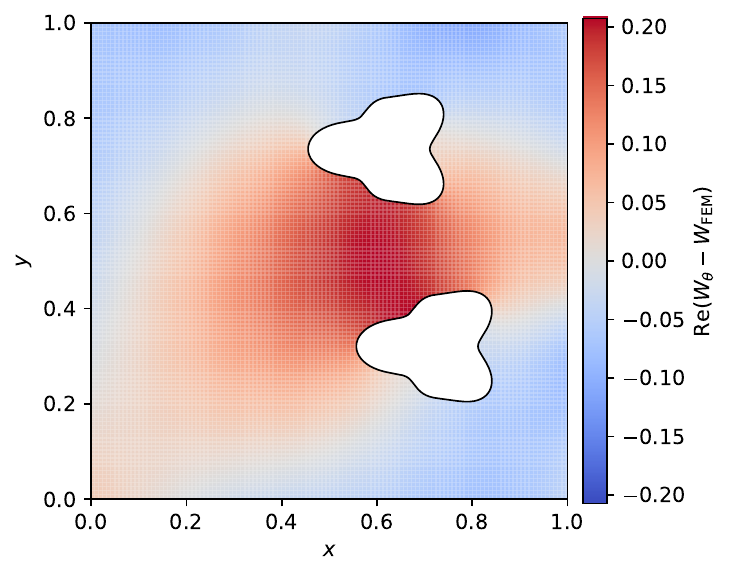}
    \caption{Real part of the error between trained model and FEM reference for an example configuration}
    \label{Fig:real_error_example}
\end{figure}

\noindent However, the error with respect to the FEM solution is not uniformly distributed across the domain. This is illustrated qualitatively in Fig.~\ref{Fig:real_error_example}.

\noindent The error is larger in the region where the two scatterers interact, as waves have multiple reflections between their boundaries. The resulting interference patterns lead to a more complex steady-state wavefield, making this region particularly challenging for the model to learn. This is where the model struggles to converge, while the wavefield over most of the domain remains comparatively easier to approximate.

\begin{figure}[t]
    \centering
    \includegraphics[width=0.8\linewidth]{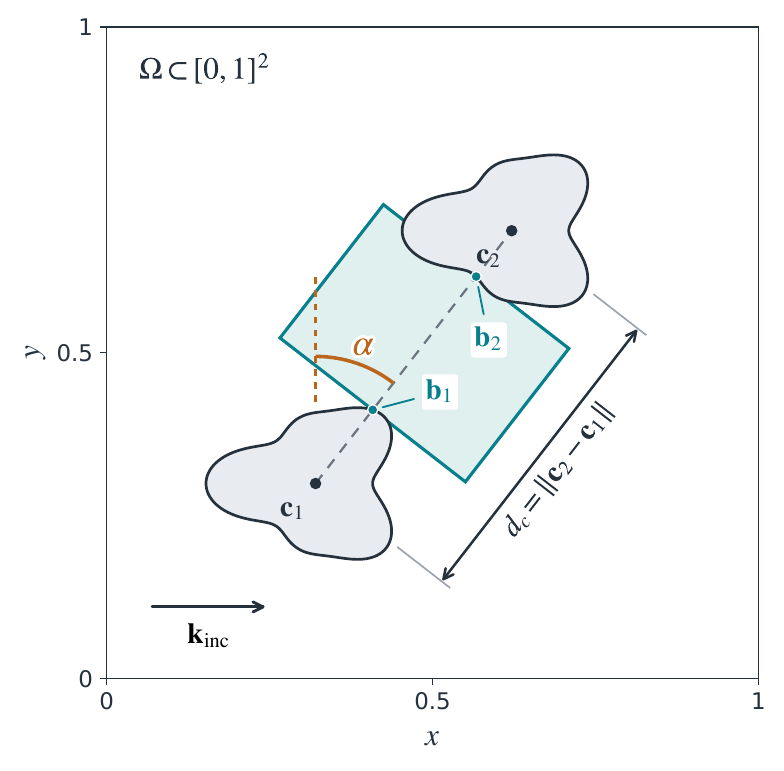}
    \caption{Corridor where error is calculated within the computational domain}
    \label{Fig:domain_geometry_corridor}
\end{figure}

\begin{figure}[t]
    \centering
    \includegraphics[width=0.8\linewidth]{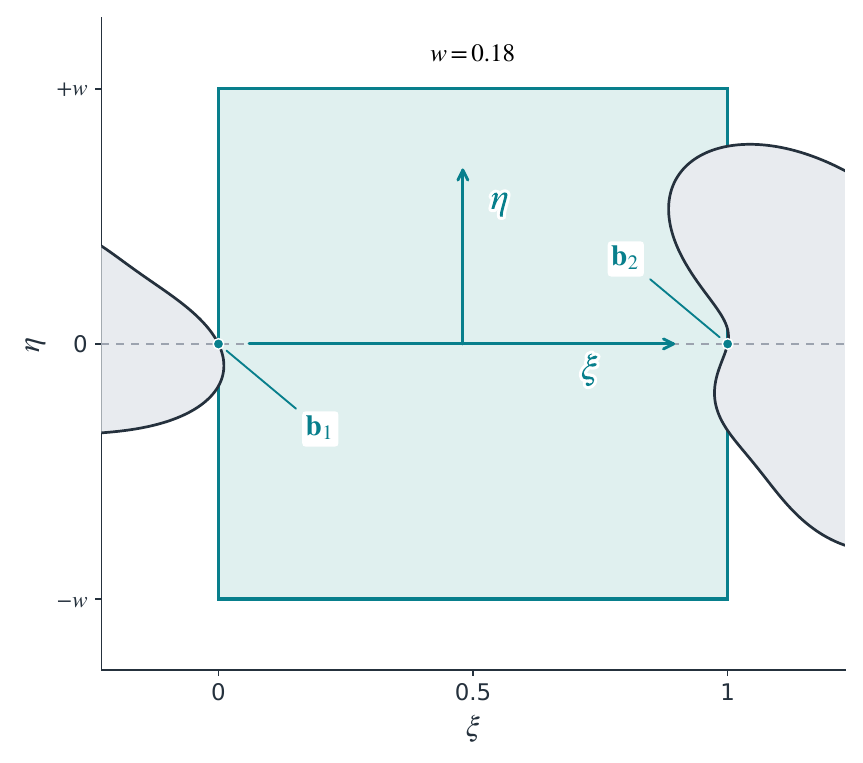}
    \caption{Local coordinates for the corridor}
    \label{Fig:corridor_coordinates}
\end{figure}

This is why we introduce additional indicators in the a posteriori analysis to locally refine the representation in the region where the interaction between the two geometries occurs. The region of interest for the evaluation of these indicators is illustrated in Fig.~\ref{Fig:domain_geometry_corridor}, where the two inclusions are shown in gray. Their relative configuration is characterized by the center-to-center distance \(d_c=\|\mathbf{c}_2-\mathbf{c}_1\|\) and the angle \(\alpha\) between the line between centers and the vertical direction. The points \(\mathbf{b}_1\) and \(\mathbf{b}_2\) mark the intersections of this line with the facing inclusion boundaries. The region in green identifies the corridor where the error is evaluated, excluding points inside the inclusions. In Fig.~\ref{Fig:corridor_coordinates}, the same corridor is expressed in longitudinal and transverse coordinates \((\xi,\eta)\).

\begin{figure}[t]
    \centering
    \includegraphics[width=0.8\linewidth]{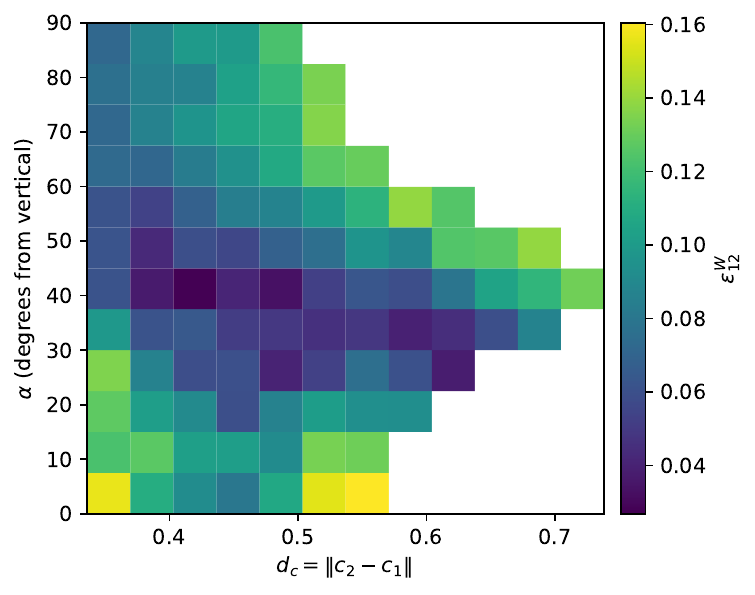}
    \caption{Relative error of the complex total field in the corridor for different configuration}
    \label{Fig:heatmap}
\end{figure}

\noindent In Fig.~\ref{Fig:heatmap}, the heatmap shows the dependence of the corridor error on distance between inclusion centers \(d_c=\|\mathbf{c}_2-\mathbf{c}_1\|\) and the angle \(\alpha\) between the line of centers and the vertical direction. Each colored cell reports the arithmetic mean of the relative \(L^2\) errors computed independently for four configurations within the corresponding bin. The evaluation comprises 392 configurations distributed across 98 populated bins of a \(12\times12\) grid. White cells indicate bins containing no sampled configurations (because these configurations could not occur). Color values are dimensionless; a value of \(0.10\) corresponds to a relative error of \(10\%\).

\noindent It is possible to identify a range of values of the angle \(\alpha\) for which the error is lower, for the bins between \(38^\circ\) and \(40^\circ\). This behavior is strongly influenced by the geometry of the inclusions, which determines the directions in which the incident wave is reflected and, consequently, how the two inclusions interact with each other. However, it is more difficult to draw a clear conclusion regarding the influence of the distance to the center.

\noindent Eq.~\ref{eq:mean_corridor_error} describes how the error is calculated.

\begin{equation}
\overline{\varepsilon}_{ij}^{W}
=
\frac{1}{4}
\sum_{c \in B_{ij}}
\left[
\frac{
    \displaystyle\sum_{\mathbf{x} \in \mathcal{Z}_{12}^{(c)}}
    \left|
        W_{\theta}^{(c)}(\mathbf{x})
        - W_{\mathrm{FEM}}^{(c)}(\mathbf{x})
    \right|^{2}
}{
    \displaystyle\sum_{\mathbf{x} \in \mathcal{Z}_{12}^{(c)}}
    \left|W_{\mathrm{FEM}}^{(c)}(\mathbf{x})\right|^{2}
}
\right]^{1/2}.
\label{eq:mean_corridor_error}
\end{equation}
where, $B_{ij}$ contains four configurations in each bin, and $\mathcal{Z}_{12}^{(c)}$ denotes the valid corridor points. $W_{\theta}^{(c)}$ and $W_{\mathrm{FEM}}^{(c)}$ are the predicted and FEM complex total fields, respectively. The displayed value is the mean of the four relative $L^2$ errors.

\begin{figure}[t]
    \centering
    \includegraphics[width=0.8\linewidth]{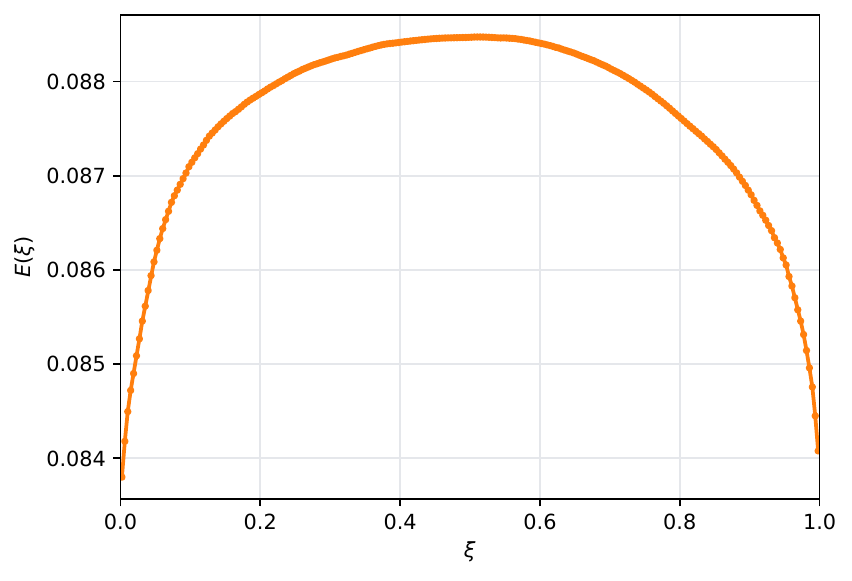}
    \caption{Mean relative $L^2$ error of the complex total field along the corridor between the inclusions.}
    \label{Fig:profile_by_family}
\end{figure}

Fig.~\ref{Fig:profile_by_family} describes the $L^2$ error of the complex total field in the corridor along its central axis. At each $\xi$, the error is computed over the valid transverse points and then averaged over the 392 configurations. The normalized coordinate $\xi$ extends from the facing boundary of the first inclusion ($\xi=0$) to the second ($\xi=1$). It can be seen that the further from the boundaries, the higher the error, even if it is a slight difference.

\noindent Of course, all these results concerning the forward part of the problem are specific to the configuration considered here, A 2D domain containing two inclusions with a given geometry. Nevertheless, they suggest a more general idea: the model tends to be less accurate in the regions where the main complexity of the problem is concentrated. %One could also examine the evolution of the error during training, which would likely show that the interaction between the two inclusions is learned last.

\subsection{Inverse problem} \label{subsec:inverse}

In practice, the inverse problem is solved by freezing the trained surrogate and optimizing only the geometric input associated with the branch network. More precisely, the optimized variables are the two encodings that use the level-set function evaluations. 
\[
(\Phi_1,\Phi_2)\in\mathbb{R}^{2M},
\]
\noindent The network weights are not updated during this procedure.

\noindent At each optimization step, the current branch variables are decoded into admissible inclusion centers. The corresponding physically consistent branch input is then reconstructed from these centers and passed to the surrogate. The surrogate prediction is evaluated at the sensor locations, and the loss is computed by comparing the predicted squared magnitude of the total field with the FEM observations.

\noindent For each test case, the optimization is initialized from several random admissible geometries. All the geometry parameters are initially set up following a uniform distribution before applying constraints (to avoid inclusion being too big for the domain and overlapping). Each initialization is optimized independently using Adam, and the solution with the smallest final loss is retained. The recovered centers are then compared with the true FEM geometry.

\subsubsection{Following the process for known geometries}

\begin{figure}[t]
    \centering
    \includegraphics[width=\columnwidth]{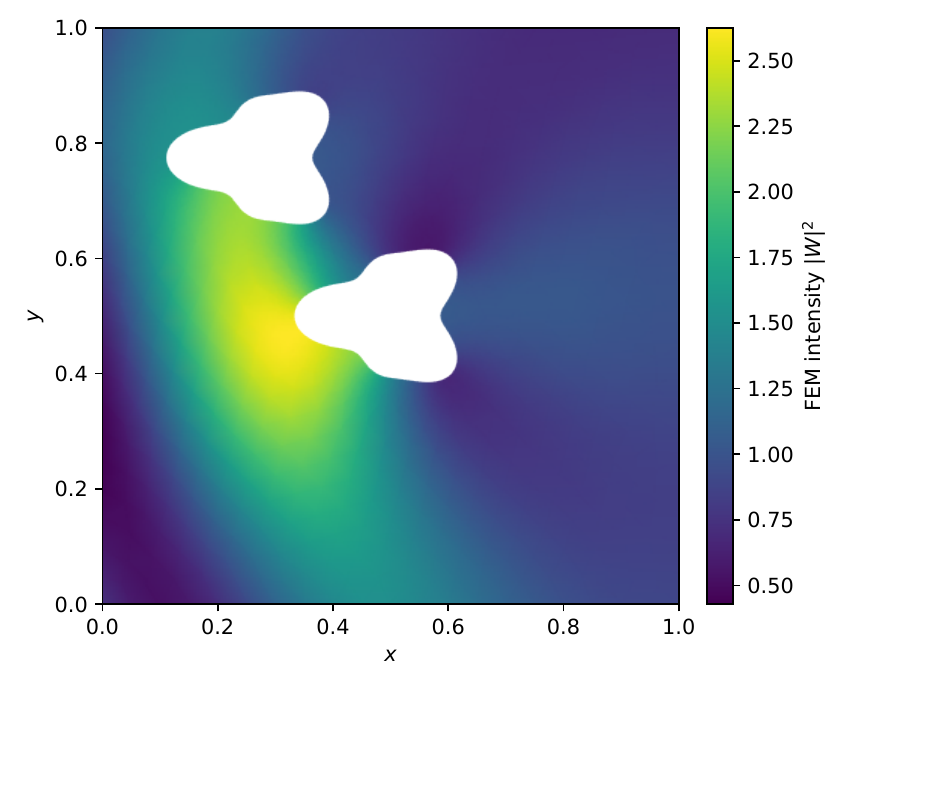}
    \caption{Reference intensity field computed by FEM.}
    \label{fig:inverse-fem}
\end{figure}

\begin{figure}[t]
    \centering
    \includegraphics[width=\columnwidth]{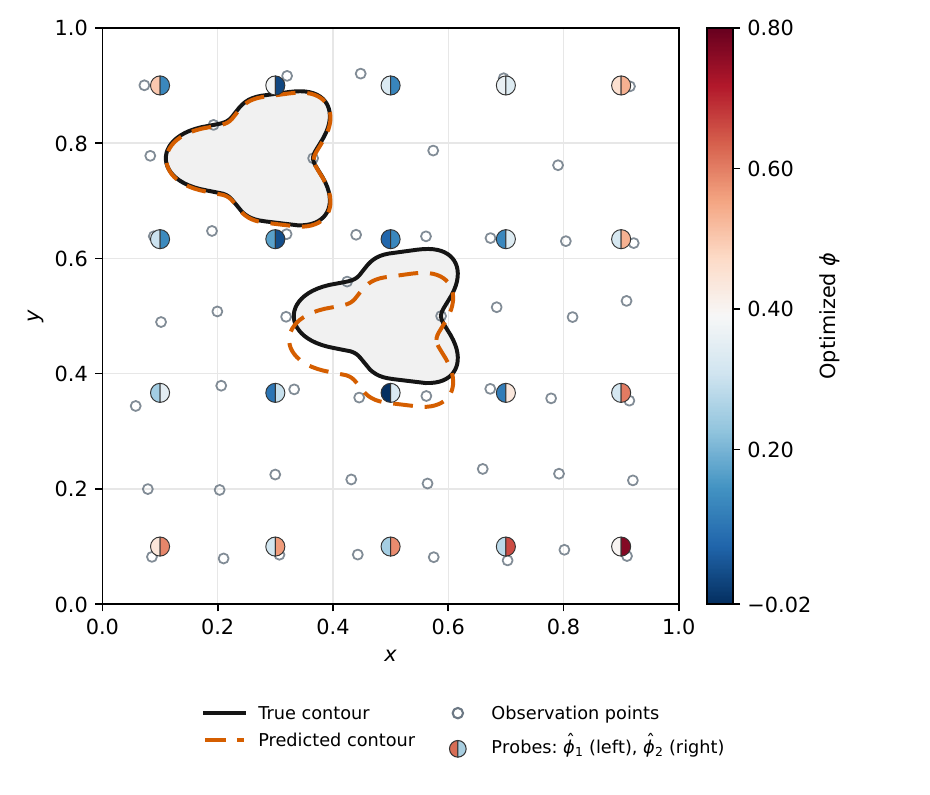}
    \caption{Inverse reconstruction from 50 noiseless observations.}
    \label{fig:inverse-reconstruction}
\end{figure}

The FEM intensity field, defined as the squared magnitude of the complex total wavefield, \(I_{\mathrm{FEM}} = |W_{\mathrm{FEM}}|^2\), as it can be seen in Fig.~\ref{fig:inverse-fem} is the reference data, from which point observations are sampled. In this example, 50 noiseless observation points are used. Observation points are chosen to be the nearest of FEM node and distributed accross the domain. Therefore the supposed sensor position depends on the mesh of each geometry, this applies to this example and all the other experiments. The weights of the surrogate are fixed, the entry values of $\phi_1$ and $\phi_2$ at the probe points are optimized to match the observed intensities. These optimized values are then used to reconstruct the inclusion contours, compared with the true geometry in Fig.~\ref{fig:inverse-reconstruction}. This example uses 50 observation points without added noise and geometries from the training family. It was chosen to have strong interaction between the two inclusions. The discrepancy for one inclusion may be due to both the limited information provided by these observations and approximation errors in the trained forward surrogate used during optimization.

\begin{figure}[t]
    \centering
    \includegraphics[width=\columnwidth]{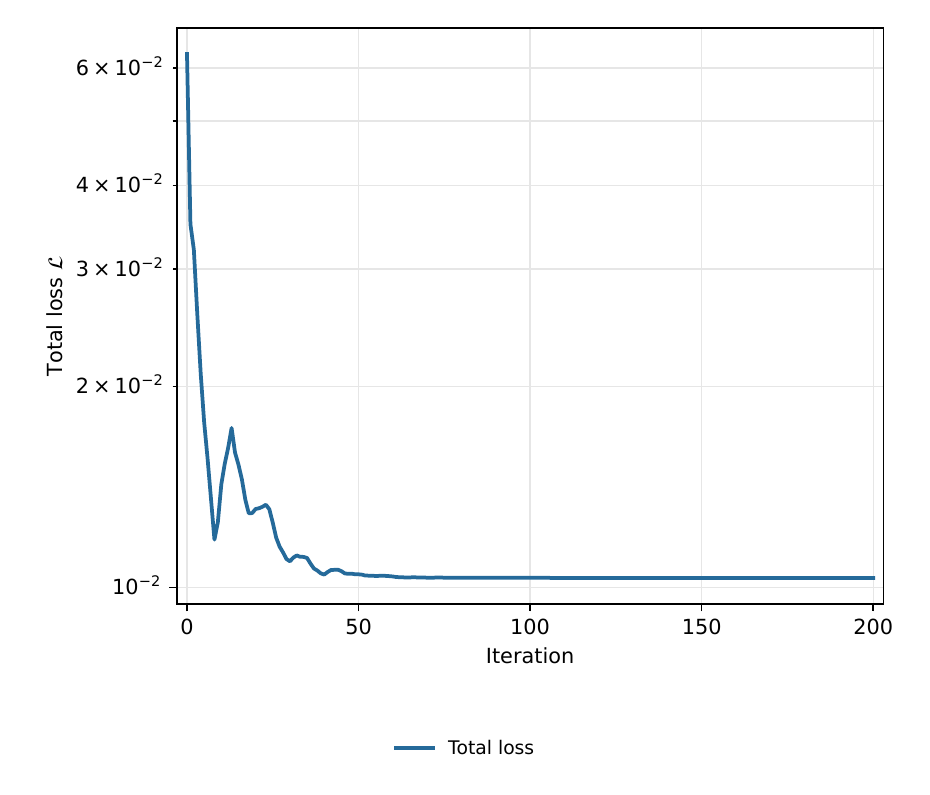}
    \caption{Evolution of the optimization loss.}
    \label{fig:inverse-loss}
\end{figure}

\subsubsection{Aggregated metrics for evaluating inversion}

\noindent To assess the robustness of the inversion, several geometries are tested, as well as different number of observations, and several levels of noise. For the first test just five configurations are considered using the same boundary shape used for training.

\begin{figure}[t]
    \centering
    \includegraphics[width=\columnwidth]{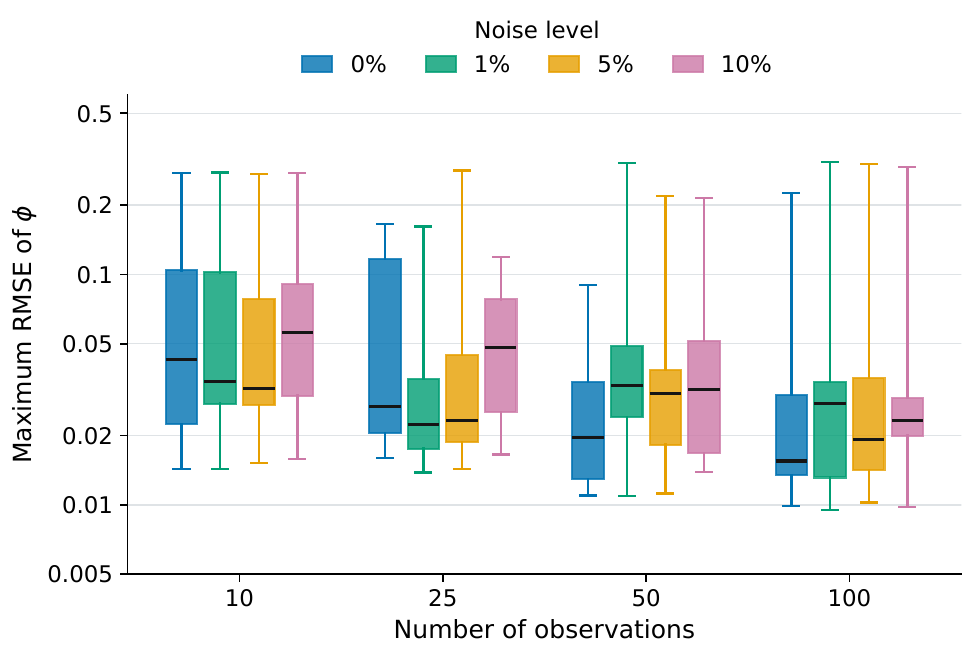}
    \caption{Errors in $\phi$ for the known shape configurations.}
    \label{fig:inverse-01-phi-errors}
\end{figure}

\noindent Here in Fig.~\ref{fig:inverse-01-phi-errors}, the optimized values $\widehat{\phi}_j$ are compared with the true values $\phi_j$ at the 20 probe points $\mathbf{q}_m$. The error is the largest root-mean-square error of the two inclusions, after optimal matching:
\[
e_\phi =
\min_{\pi \in S_2}
\max_{j \in \{1,2\}}
\sqrt{\frac{1}{20}\sum_{m=1}^{20}
\left[\widehat{\phi}_j(\mathbf{q}_m)
-\phi_{\pi(j)}(\mathbf{q}_m)\right]^2},
\]
where $S_2$ contains the two possible inclusion matchings. 

\noindent One might wonder why we take the greater of the two distances, rather than the smaller one. It is because if just one shape is away from its true position, it is enough to be a bad inversion. It is strongly related to the error over the $\phi$ shown in Fig.~\ref{fig:inverse-01-phi-errors}.

\noindent It points out localization errors over five geometric configurations and three repetitions per condition. New repetition means the inversion is executed again with new noises if there should be one, and with a new initialization of the $\phi$ values at the same fixed observation points.

\begin{figure}[t]
    \centering
    \includegraphics[width=\columnwidth]{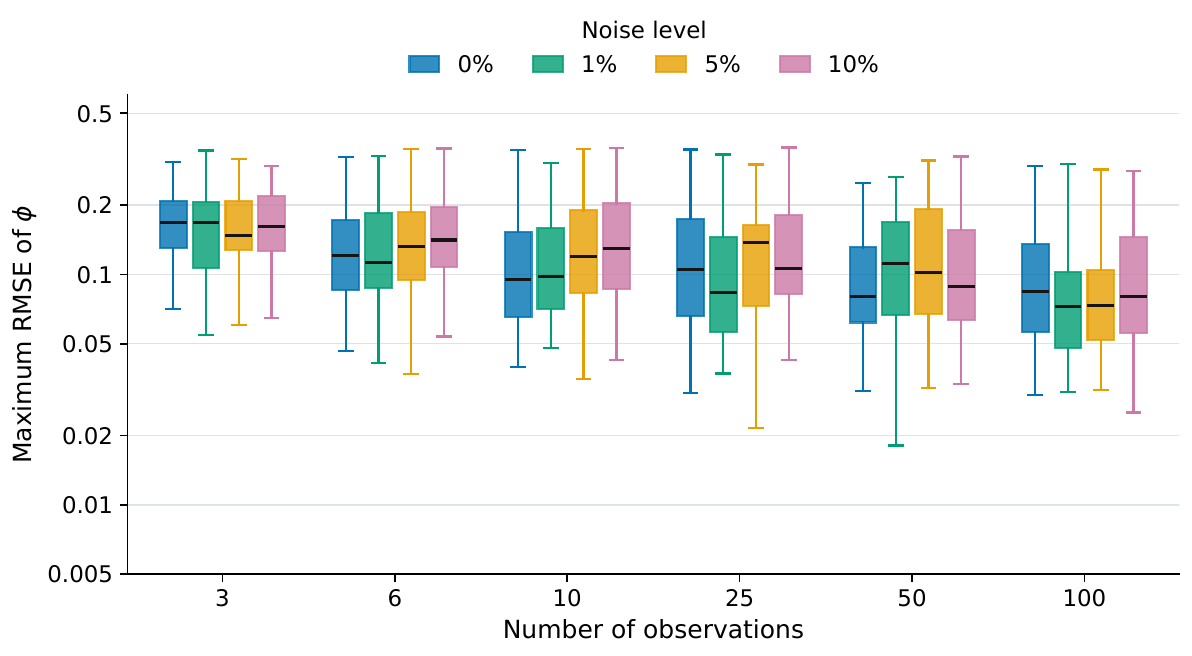}
    \caption{Errors in $\phi$ for circular inclusions.}
    \label{fig:inverse-03-phi-errors}
\end{figure}

\begin{figure}[t]
    \centering
    \includegraphics[width=\columnwidth]{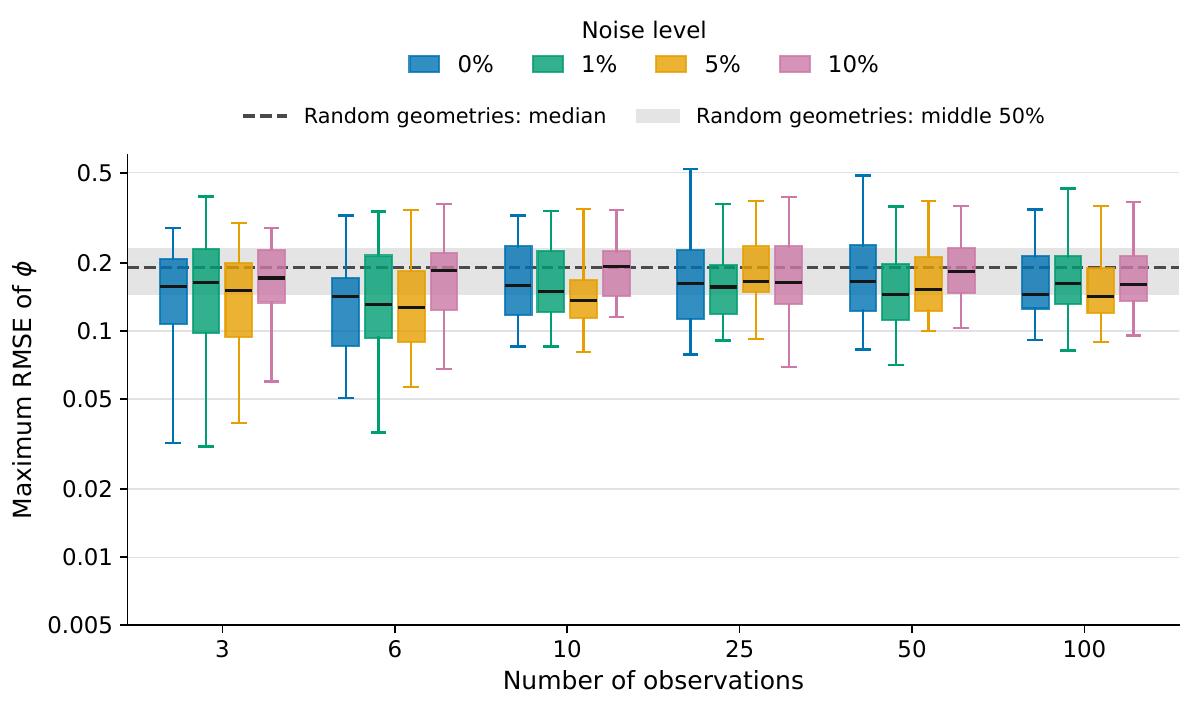}
    \caption{Errors in $\phi$ for random contours.}
    \label{fig:inverse-04-phi-errors}
\end{figure}

\noindent To test generalization, the same procedure is applied to other geometries: 15 configurations with circular inclusions of arbitrary radii, and 25 configurations with randomly generated contours. As in the previous tests with known contours each configuration is tested with 10, 25, 50, and 100 observation points, but this time for the circular and random contours there are additional tests using 3 and 6 points. Gaussian noise is added to the FEM intensities with standard deviations of 0\%, 1\%, 5\%, and 10\% of their root mean square value. The negative values are clipped to zero. Each geometry-noise combination is repeated three times with different initialization, using the same trained surrogate without retraining. The errors on $\phi$ for the configuration with circular inclusions is described by Fig.~\ref{fig:inverse-03-phi-errors} and for the random geometries by Fig.~\ref{fig:inverse-04-phi-errors}. The latter also includes a random baseline: 1,000 randomly generated inclusion pairs per true geometry were computed using the same error metric. Its median and middle 50\% are represented by the dashed line and shaded band.

\noindent These results show that the model can recover scatterer configurations belonging to the family of geometries (with same scatterer geometry) considered during training. However, quantitative reconstruction accuracy decreases when the scatterer geometries differ from those used during training. Reconstruction accuracy decreases as the noise level in the observation points increases and the number of points used to encode the geometry decreases.

\noindent The qualitative results are more nuanced. As illustrated by the examples provided in the Appendix (Figs.~\ref{fig:inverse-known-shape}, \ref{fig:inverse-circle-shape}, and \ref{fig:inverse-random-shape}), the model is still able, in some cases, to recover the approximate positions of unseen scatterers, even when their contours or radii are not accurately reconstructed. For example the upper left triangular part in Fig.~\ref{fig:inverse-random-shape}, even when their contours are not accurately reconstructed. It is less obvious for the circle geometries, in \ref{fig:inverse-circle-shape} the last domain of first and last row could be considered correct.

\section{State of the art} \label{sec:related_work}

Within this literature, for the development of machine learning to address inverse problems, as discussed in the review by Rezaio et al. \cite{rezioReviewRecentMachine2026}, it is possible to distinguish two broad categories. The first consists of agnostic methods, which do not explicitly incorporate physical laws and instead learn the underlying behaviour purely from data. The second consists of physics-informed methods, which embed physical constraints into the learning process. Our proposed approach belongs to this latter category.

\noindent Let us first discuss the most important works using agnostic methods. Zhu et al. \cite{zhuFourierDeepONetFourierenhancedDeep2023} propose Fourier-DeepONet, a supervised data-driven framework for seismic FWI that directly maps surface seismic measurements to subsurface velocity models. Unlike conventional DeepONets, whose trunk network generally takes spatial coordinates as input, their architecture uses the source parameters, frequency and locations, while the branch network encodes the measured seismic data at the surface. Rather than relying on a simple feed-forward decoder, the proposed architecture employs Fourier and U-Fourier layers. %They benchmarked in experiments their method with other.

\noindent This paper has been widely cited. The method operates directly in the time domain using the acoustic wave equation rather than the frequency-domain Helmholtz equation, which allows it to capture transient wave propagation effects. The model is trained over source frequencies ranging from 5 to 25Hz, and the authors observe that the inversion is generally more difficult at lower frequencies, with larger errors near 5Hz than at higher frequencies. The network directly learns the inverse mapping from seismic measurements and source parameters to the subsurface velocity field. The robustness of the approach is also evaluated under different levels of measurement noise, source noise, and missing receiver traces, and its performance is compared with several existing data-driven inversion methods. However, the method remains explicitly data-driven: the training pairs are generated using a conventional numerical wave solver, and the resulting ground truth velocity fields supervise the learning process.

\noindent One could also cite the work of Yang et al. \cite{yangRapidSeismicWaveform2023}, which is similar to the latter. Although, their neural operator takes the source location together with the $V_P$ and $V_S$ velocity models as inputs and predicts the complete elastic wavefield. The network therefore first learns a surrogate of the forward problem. Once trained, its parameters are frozen, and the inverse problem is solved by differentiating the waveform misfit through the surrogate with respect to the velocity models, allowing $V_P$ and $V_S$ to be iteratively updated using automatic differentiation. But again, it is trained on expensive simulated data obtained by finite differences.

\noindent For a long time, methods based on convolution have been widely used in this field \cite{liDeepNISDeepNeural2019} \cite{weiDeepLearningSchemesFullWave2019} \cite{fanSolvingInverseWave2019} \cite{zhangUnrolledConvolutionalNeural2023}. This is partly because seismic maps, and more generally spatial maps of wave propagation parameters, such as velocity or refractive index, can naturally be treated as image data. It is also because the differential operators involved in the governing physical equations can, at the discrete level, be interpreted as convolutional operations.

\noindent We can, however, focus on a more recent approach, which introduces another form of convolution for wave problem. Indeed, Singh et al. in \cite{singh2026graph} propose a learning method using Graph Convolutional Networks (GCNs) for Full Waveform Inversion (FWI). The main idea is to represent the physical domain as a graph, which makes it possible to work with irregular meshes and non-rectangular geometries. Each node of the graph corresponds to a point of the mesh, and the network predicts a value associated with the local material degradation. This value acts as a scaling factor on the volumetric density ($\rho$), thereby indicating whether the material is damaged.

\noindent The input to the GCN is not the raw wavefield itself, but the adjoint gradient of a loss function measuring the mismatch between the observed wavefield and the simulated candidate wavefields. This gradient is first computed on the mesh and then assigned to the graph nodes as their initial feature values.

\noindent The term ``convolution'' is used because, for each node, the information from neighboring nodes contributes to the update of the quantity of interest. This graph convolution is performed through several message-passing steps over the mesh. In the first part of the network, corresponding to the encoder, the scalar feature initially associated with each node, namely the adjoint gradient value, is progressively lifted to a higher dimension representation. In the second part, corresponding to the decoder, this latent representation is reduced back to a scalar value, which represents the predicted material degradation at each node.

\noindent After several message passing steps, each node contains information not only from its direct neighbors, but also indirectly from the neighbors of its neighbors, and so on. The graph connectivity defines which nodes exchange information, while the trainable parameters of the GCN define how this information is transformed and aggregated.

\noindent The network is first pre-trained on 2D cases for which the true damage distributions are known. Then, during the FWI procedure, the pre-trained GCN is used to predict a material distribution on more complex geometries, including three dimensional cases. A physical wave solver evaluates the wavefield generated by this predicted material distribution, compares it with the observed data, and the weights of the GCN are further adjusted in order to improve the reconstruction.

\noindent One possible limitation is that the same weight matrices are shared across all nodes, even though the underlying mesh is not necessarily regular. As a result, neighboring nodes may be treated through the same learned transformation despite differences in local mesh spacing, element size, or geometric configuration.

\noindent Another limitation is that the method still relies on data generated by a finite element solver. This dependency appears both during the pre-training stage, where synthetic training data and adjoint gradients must be generated, and during the inversion stage, where the predicted material distribution for new geometries is evaluated through the physical wave solver. Moreover, the network does not directly predict the wave fields, it predicts material distribution.

\noindent We now turn to the physics-informed part of the literature and one of the first work for solving inverse problem with physics informed is the one of Chen et al.~\cite{chenPhysicsinformedNeuralNetworks2020a}. They used it for inverse scattering problems in nano-optics and metamaterials. For each configuration, the PINN represents the electromagnetic field as a function of the spatial coordinates, while the unknown permittivity is optimized together with the network parameters. However, although the physics is enforced during training, they require synthetic data obtained with FEM simulation. Moreover, the PINN must be retrained for each inverse problem considered. This constitutes one of the main differences from our approach. Our method does not require synthetic solution data for training, except for validation purposes, and once the model has been trained, the computational cost of each inversion remains low. This makes the proposed method more suitable for repeated use and operational deployment.

\noindent Chatzopoulos and Koutsourelakis introduce GenPANIS in \cite{chatzopoulosGenPANISLatentvariableGenerative2026}. It is a probabilistic generative framework for forward and inverse PDE problems in multiphase heterogeneous media. It proposes to encode the pixelized domain describing the microstructure into a lower dimension continuous latent space, on which gradient-based inference can be performed. From this latent space, the model can produce the solution field for the forward problem: the latent variable is first mapped to a coarse representation with physical meaning which is then used by a coarse-grained PDE solver to compute a coarse solution field. This coarse solution is subsequently lifted to a finer representation of the solution field. The same latent representation can also be used for the inverse problem: from observations of the solution field, the model infers a posterior distribution over the latent variable and then decodes it to reconstruct the corresponding microstructure.

\noindent Regarding their benchmark on a Helmholtz problem, from a physical point of view, using an angular frequency of ($\omega = 1~\mathrm{rad.s^{-1}}$) makes the problem only weakly oscillatory on the domain ([0,1]). This is also numerically convenient for their ``virtual'' training data, since the physics residual used to guide the learning process is not too strongly unbalanced. In this setting, the solution fields are mainly determined by a simple boundary condition, namely a Dirichlet condition ($u = 1$).

\noindent Their framework is more suited to heterogeneous media. More generally, the physical problem considered is not the same as ours. Their approach is mainly designed for multiphase, often binary, heterogeneous media, whereas our setting focuses on a homogeneous medium containing inclusions, with an incident wave propagating through the domain.

\noindent Moreover, the mapping from a fine microstructure to a latent space, followed by a coarse grained resolution step, may limit the model’s ability to accurately represent fine wave phenomena such as reflections and diffractions.

\noindent One could also mention Saba et al. \cite{sabaPhysicsinformedNeuralNetworks2022}, it proposes MaxwellNet, a physics-informed U-Net that learns the forward scattering operator mapping a spatially varying refractive-index distribution to the corresponding complex scattered field. Its predictions are constrained by the residual of the scalar Helmholtz equation, though the Laplacian is not evaluated through automatic differentiation but using fourth-order finite differences on a regular grid with PML boundaries. It means it needs to consider grid spacing, it is not mesh free. It also aims at reconstructing heterogeneous media. Its generalization capability depends on the distribution of the training data, but its inference, once trained, is inexpensive, just like what we propose.

\noindent Thus, we propose a method tailored to homogeneous isotropic materials containing inclusions whose geometry is to be recovered. More specifically, we introduce a differentiable model that learns the operator mapping the domain geometry to the scattered field generated by a given incident wave. This is achieved without supervised training data: the model is trained only by penalizing the residual of the Helmholtz equation. Once trained, its differentiable structure allows recovering the inclusion geometry from observation points of the scattered field through gradient descent.

\section{Conclusion and perspectives} \label{sec:conclusion_perspectives}

This work builds on a methodology developed in previous work for learning the forward solution operator using a neural network. The objective was to demonstrate that the resulting differentiable model can also be used to solve the corresponding inverse problem by optimizing the points used to encode the geometry of rigid inclusions. This approach proves effective, with the inverse problem being solved with accuracy for geometries covered during training. However, the model shows limited generalization capabilities when applied to geometries beyond those encountered during training.

\noindent Several extending ideas could be investigated. In particular, while the model is said to be trained over a continuous space of scatterer configurations, this continuity concerns only the positions of the scatterers, whose contours remain fixed. One could check whether the learning process can be extended to a continuous space of scatterer geometries, allowing their shapes to vary as well.

\noindent Further investigation is also needed to determine the optimal number of points used to encode the geometry, considering their impact on the entire process, from learning the forward operator to solving the inverse problem.

\noindent There still several challenges to address in order to move towards more realistic physical configurations. The present study remains limited to 2D setting, considers only the scalar Helmholtz equation, and does not account for wave transmission through the inclusions.

\appendices
\section{Checking the FEM error} \label{app:fem_consistency}

To validate the training, solution fields are compared to finite element simulation. Those are performed with the open-source \textsc{FreeFem++} library \cite{MR3043640}. The forward problem is set up as described in \ref{subsec:forward_problem} with the same value for every variables. Here is the corresponding weak formulation.

\begin{equation}
\begin{aligned}
&\int_{\Omega_0}\Big(\rho_{0}\,\omega^{2}\,W_{s}\,v-\mu_{0}\,\nabla W_{s}\cdot\nabla v\Big)\,\mathrm{d}\Omega \\
&\quad+\int_{\Gamma_{\mathrm{out}}} i\,\mu_{0}\,k_{0}\,W_{s}\,v\,\mathrm{d}\Gamma \\
&\quad-\int_{\Gamma} \mu_{0}\,i\,k_{0}\,(\mathbf{d}\cdot\mathbf{n})\,W_{\mathrm{inc}}\,v\,\mathrm{d}\Gamma
=0.
\end{aligned}
\label{eq:weak_form_ws}
\end{equation}

\noindent In order to ensure that the FEM approximation does not account for a significant part of the comparison error, a mesh refinement comparison is performed for this given problem.

\begin{figure*}[!t]
    \centering

    % Première ligne
    \subfloat[$\operatorname{Re}\!\left(W_{h/4}\right)$%
    \label{fig:mesh_real_reference}]
    {
        \includegraphics[width=0.31\textwidth]{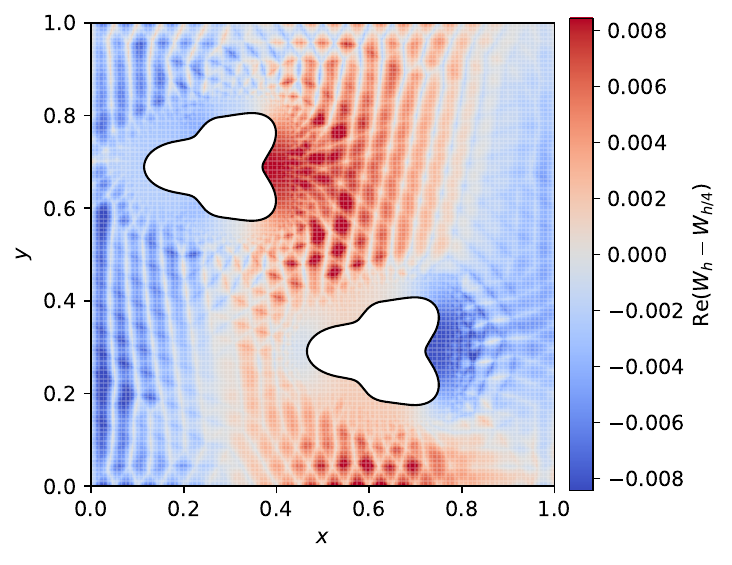}
    }
    \hfill
    \subfloat[$\operatorname{Re}\!\left(W_h-W_{h/4}\right)$%
    \label{fig:mesh_real_error}]
    {
        \includegraphics[width=0.31\textwidth]{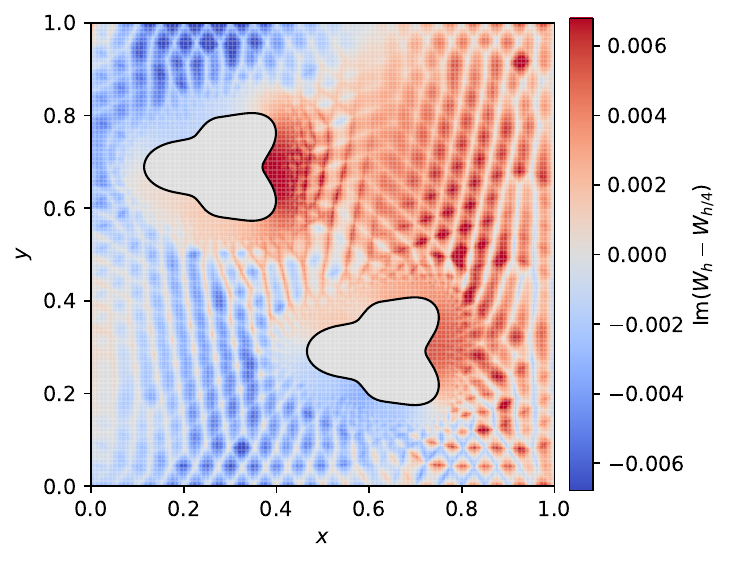}
    }
    \hfill
    \subfloat[Amplitude error%
    \label{fig:mesh_amplitude_error_top}]
    {
        \includegraphics[width=0.31\textwidth]{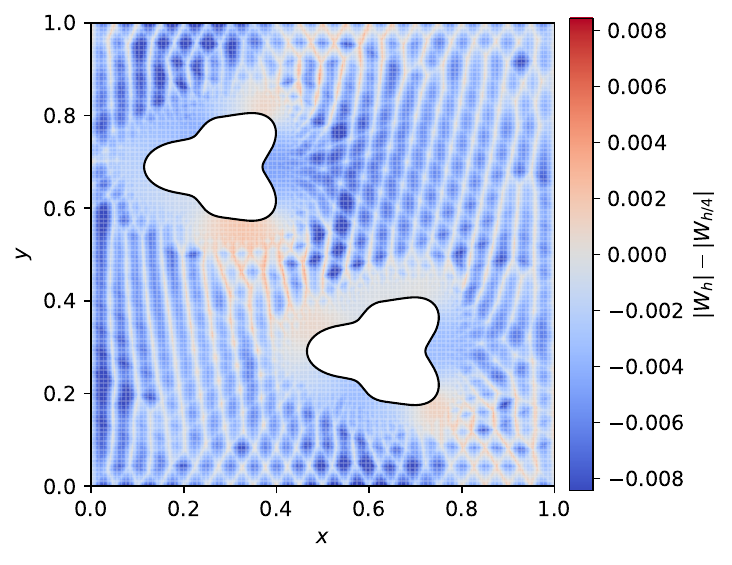}
    }

    \caption{
        Comparing the field computed with mesh
        sizes $h$ and $h/4$. These are difference between the two discretizations, the real part of the field, the imaginary part and the amplitude. 
    }
    \label{fig:mesh_convergence}
\end{figure*}

%Pour les champs issus de maillages différents, on crée une grille commune sur laquelle on interpole les champs pour pouvoir les comparer aux mêmes points

\noindent Fields obtained from different meshes are interpolated onto a common grid, allowing the comparison to be performed at identical spatial points. Fig.~\ref{fig:mesh_convergence} shows a single representative configuration; the remaining geometries are similar enough for it to be representative. Table \ref{tab:FEM_conv} reports the difference between the validation mesh used in this paper and a four-times finer mesh. We can conclude that the mesh size chosen for validation is sufficiently fine.

\begin{table}[h]
\centering
\begin{tabular}{lc}
\hline
Quantity & Mean relative error \\
\hline
$\varepsilon_{|W|}$ & $2.80\times 10^{-3}$ \\
$\varepsilon_{\operatorname{Re}W}$ & $4.09\times 10^{-3}$ \\
$\varepsilon_{\operatorname{Im}W}$ & $5.27\times 10^{-3}$ \\
\hline
\end{tabular}
\caption{Mean relative FEM convergence errors between $W_h$ and $W_{h/4}$ over the 7 random tested configurations.}
\label{tab:FEM_conv}
\end{table}

% Pour s'assurer que l'approximation FEM ne compte pas pour une trop grande part dans l"erreur de comparaison, on vérifie la sensibilité du champs solution au rafinement de la du maillage. 

% C'est fait pour une configuration. Les autres géométries sont jugées suffisamment semblables pour ne pas faire cette verification pour chaque configuration.

\section{The DeepONet framework}\label{deeponet_appendix}

\begin{figure*}[t]
    \centering
    \includegraphics[width=0.75\linewidth]{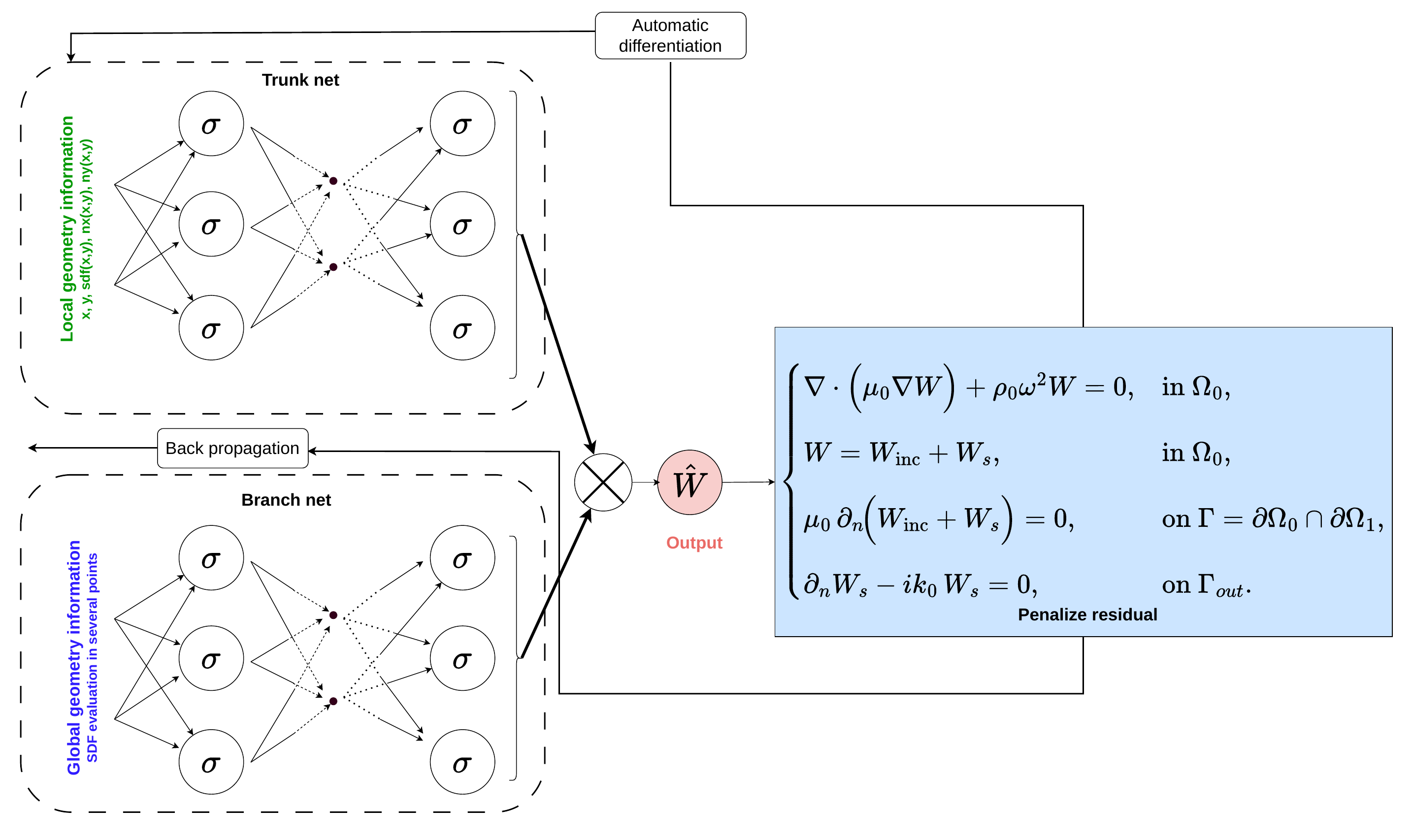}
    \caption{Schematic representation of the physics-informed DeepONet solving a Helmholtz problem. The blue rectangle highlights the decomposition of total wave field into the incident field $W_{inc}$ and the scattered field $W_{s}$}
    \label{Fig:deeponet}
\end{figure*}

Automatic differentiation (AD) provides a way to compute derivatives of neural network outputs with respect to their inputs or parameters by applying the chain rule through the computational graph. This principle can also be combined with neural operator architectures such as DeepONets that is used here. Introduced in \cite{luDeepXDEDeepLearning2021}, DeepONets are designed to learn mappings between function spaces and can therefore learn linear or nonlinear operators. Their architecture relies on two coupled sub-networks, referred to as the branch net and the trunk net, as illustrated in Fig.~\ref{Fig:deeponet}.

%Ici, ce qui change par rapport au travail amont \cite{barlogisLearningHelmholtzEquation2026}, c'est entre autre qu'il y a deux inclusions sur un domaine. Ainsi, ce qui arrive en entrée du branch est dans le même esprit, seulement cette fois pour deux inclusions.

\noindent Here, one of the differences with respect to the previous work \cite{barlogisLearningHelmholtzEquation2026} is that two inclusions are considered within the domain. Accordingly, the input provided to the branch network follows the same principle, but is now extended to account for two inclusions.

\begin{figure}[t]
    \centering
    \includegraphics[width=1.\linewidth]{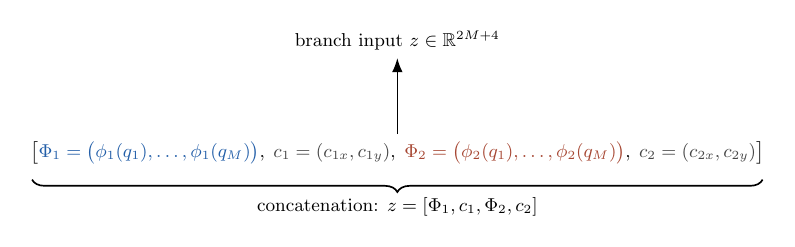}
    \caption{Geometries encoding that serve as branch net inputs}
    \label{Fig:branch_input_encoding}
\end{figure}

\noindent Fig.~\ref{Fig:branch_input_encoding} illustrates the geometric input provided to the branch network. For each inclusion, the radial level-set function is evaluated at the same fixed set of probe points \(\{q_m\}_{m=1}^{M}\). This gives two vectors
\[
\Phi_1 = \big(\phi_1(q_1),\ldots,\phi_1(q_M)\big),
\qquad
\Phi_2 = \big(\phi_2(q_1),\ldots,\phi_2(q_M)\big).
\]
\noindent These vectors encode the geometry of each inclusion through level-set field sampled at fixed locations in the computational domain. This is described in previous work \cite{barlogisLearningHelmholtzEquation2026}. They are then concatenated with the corresponding center coordinates \(c_1=(c_{1x},c_{1y})\) and \(c_2=(c_{2x},c_{2y})\), leading to the branch input
\[
z =
\big[
\Phi_1,\; c_1,\; \Phi_2,\; c_2
\big]
\in \mathbb{R}^{2M+4}.
\]
\noindent In the present implementation, \(M=20\), so that the branch input dimension is \(44\). This encoding allows the branch network to receive a description of the domain geometry with two inclusions.

\begin{table}[ht]
\centering
\small
\begin{tabularx}{\columnwidth}{lX}
\hline
Hyperparameter & Value \\
\hline
Output & \((u_s, v_s)\), real and imaginary parts of the scattered field \\
Geometry input dim. & \(44\) \\
Trunk input dim. & \(12\) \\
Fusion dim. & \(16\) \\
Main net & \(4\) hidden layers, width \(128\) \\
Geometry net & \(3\) hidden layers, width \(128\) \\
Activation & \(\tanh\) \\
Initializer & Glorot normal \\
\hline
Initial training & \(100000\) epochs, learning rate \(7\times10^{-4}\) \\
Resume training & \(150000\) epochs, learning rate \(3\times10^{-4}\) \\
Total training & \(250000\) epochs \\
Optimizer & Adam \\
Resampling period & \(2000\) epochs \\
\hline
Interior points & \(12096\) \\
Near-inclusion band points & \(16384\) \\
Total PDE points & \(28480\) \\
Outer boundary points & \(4096\) \\
Inclusion boundary points & \(0\) \\
Test points & \(1000\) \\
\hline
Center range in \(x\) & \([0.2780,\,0.7734]\) \\
Center range in \(y\) & \([0.2263,\,0.7737]\) \\
Minimum center distance & \(0.3361\) \\
Inclusion sampling band width & \(0.06\) \\
\hline
Ersatz transition width & \(\varepsilon=0.01\) \\
Minimum material factors & \(\mu_{\min}/\mu_0=10^{-6}\), \(\rho_{\min}/\rho_0=10^{-6}\) \\

\hline
\end{tabularx}
\caption{Training and architecture hyperparameters of the final two-inclusion surrogate model.}
\label{tab:surrogate_hyperparameters}
\end{table}

\section{Some results for the inverse problem} \label{app:inverse}

\begin{figure}[t]
    \centering
    \includegraphics[width=\columnwidth]{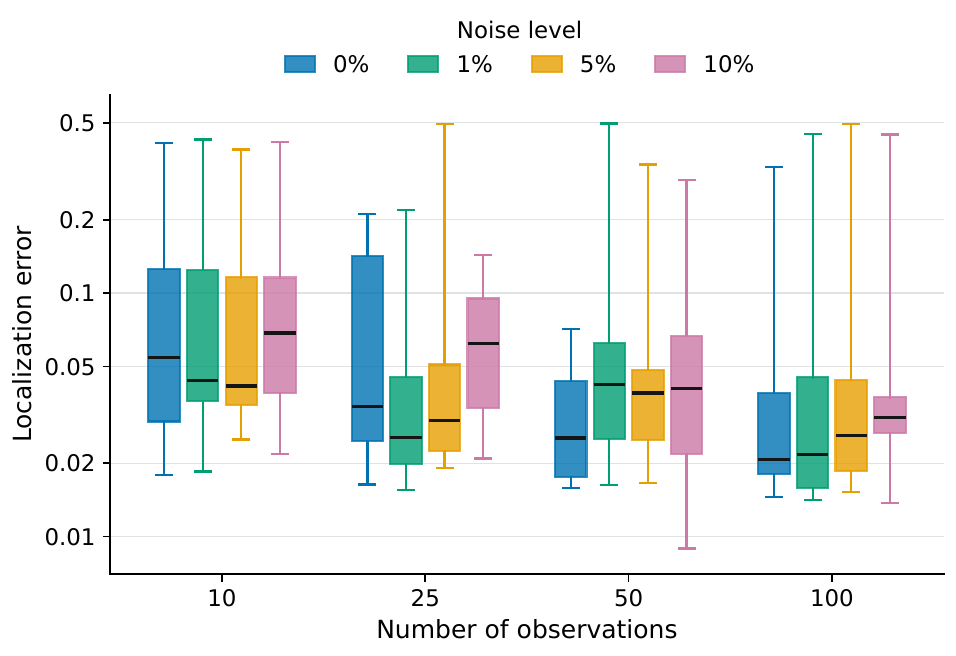}
    \caption{Localization errors for the training shape across observation counts and noise levels.}
    \label{fig:inverse-01-error-distributions}
\end{figure}

Here, \noindent Fig.~\ref{fig:inverse-01-error-distributions} aggregate an error for different configurations. For each inversion, the localization error is the maximum Euclidean distance between the predicted and corresponding true inclusion centers:
\[
e = \max\left(
\|\widehat{\mathbf{c}}_1 - \mathbf{c}_1\|_2,\,
\|\widehat{\mathbf{c}}_2 - \mathbf{c}_2\|_2
\right).
\]

\noindent Boxes show the range between 25\% and 75\%, black lines the median, and whiskers the minimum and maximum. It is on a logarithmic scale. Increasing the number of observations generally reduces the median error, although large errors persist in some runs. The effect of noise is not monotonic across the tested conditions. It could be said that for those first aggregate error, the sample are not numerous

\noindent Another interesting metric, particularly for the circles and random geometries, measures the overlap between the true and reconstructed geometries. The overlap error is defined as
\[
e_{\mathrm{overlap}}
= 1-\frac{|G\cap\widehat{G}|}{|G\cup\widehat{G}|},
\]
\noindent where $G$ and $\widehat{G}$ are the unions of the true and reconstructed inclusion regions, respectively, and $|\cdot|$ is the area. It is zero for identical regions and one for no overlap. The violin plots in  show its distribution for each observation count and noise level.

\begin{figure}[t]
    \centering
    \includegraphics[width=\columnwidth]{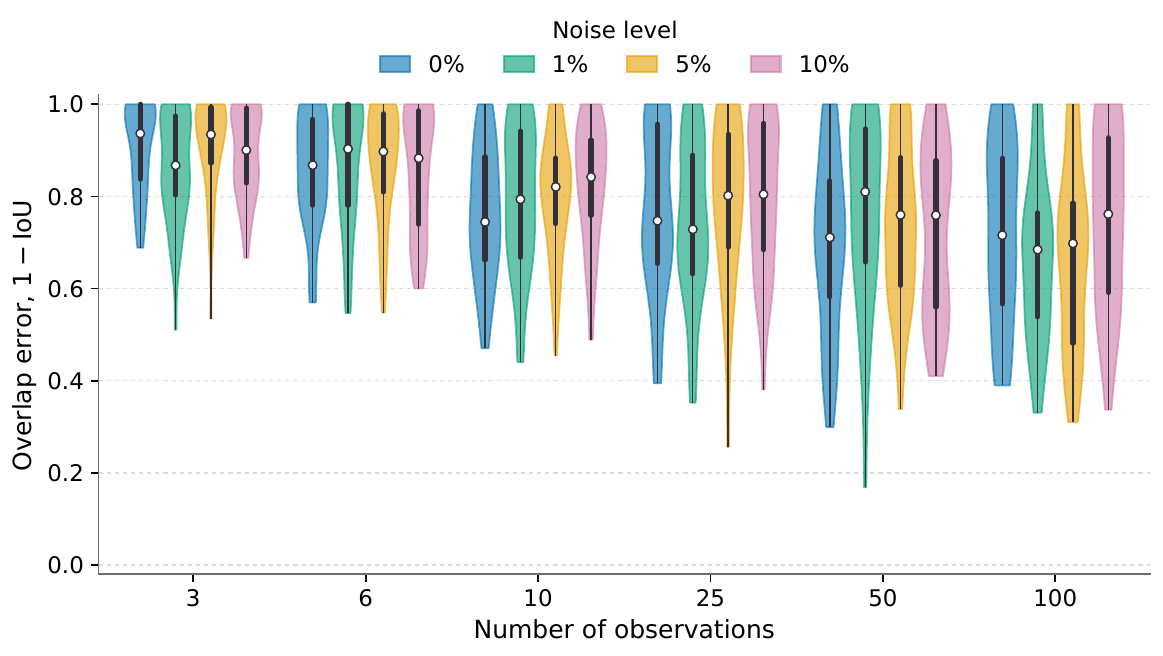}
    \caption{Overlap errors for circular contours.}
    \label{fig:inverse-03-overlap}
\end{figure}

\begin{figure}[t]
    \centering
    \includegraphics[width=\columnwidth]{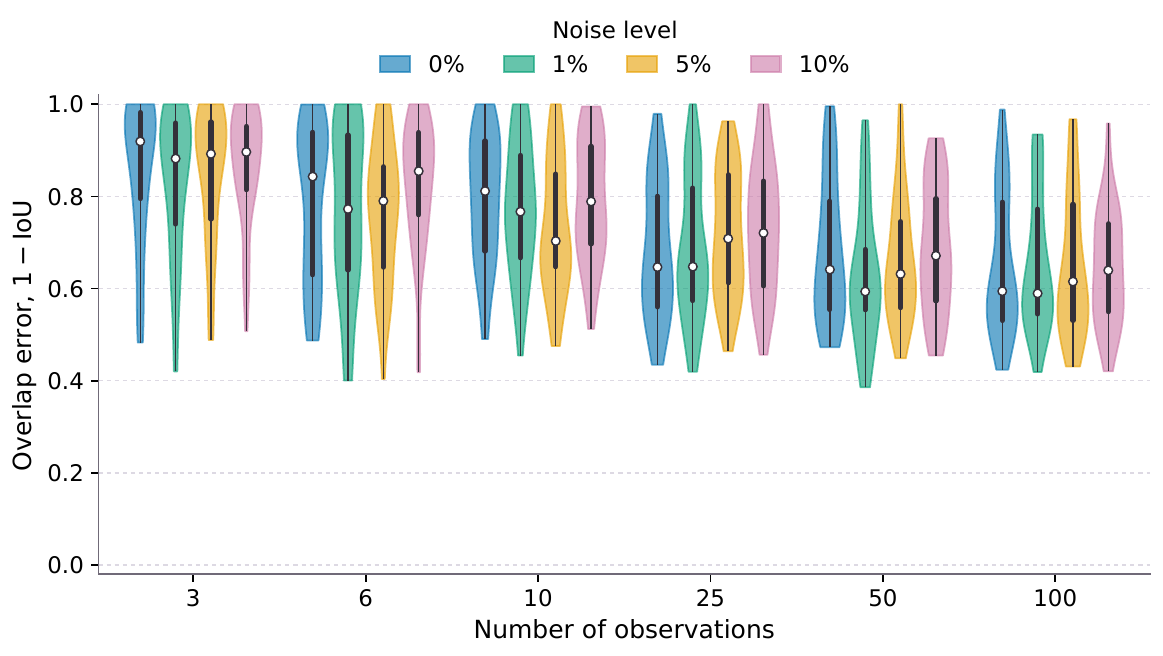}
    \caption{Overlap errors for random contours.}
    \label{fig:inverse-04-overlap}
\end{figure}

\begin{figure*}[t]
    \centering
    \includegraphics[width=\textwidth]{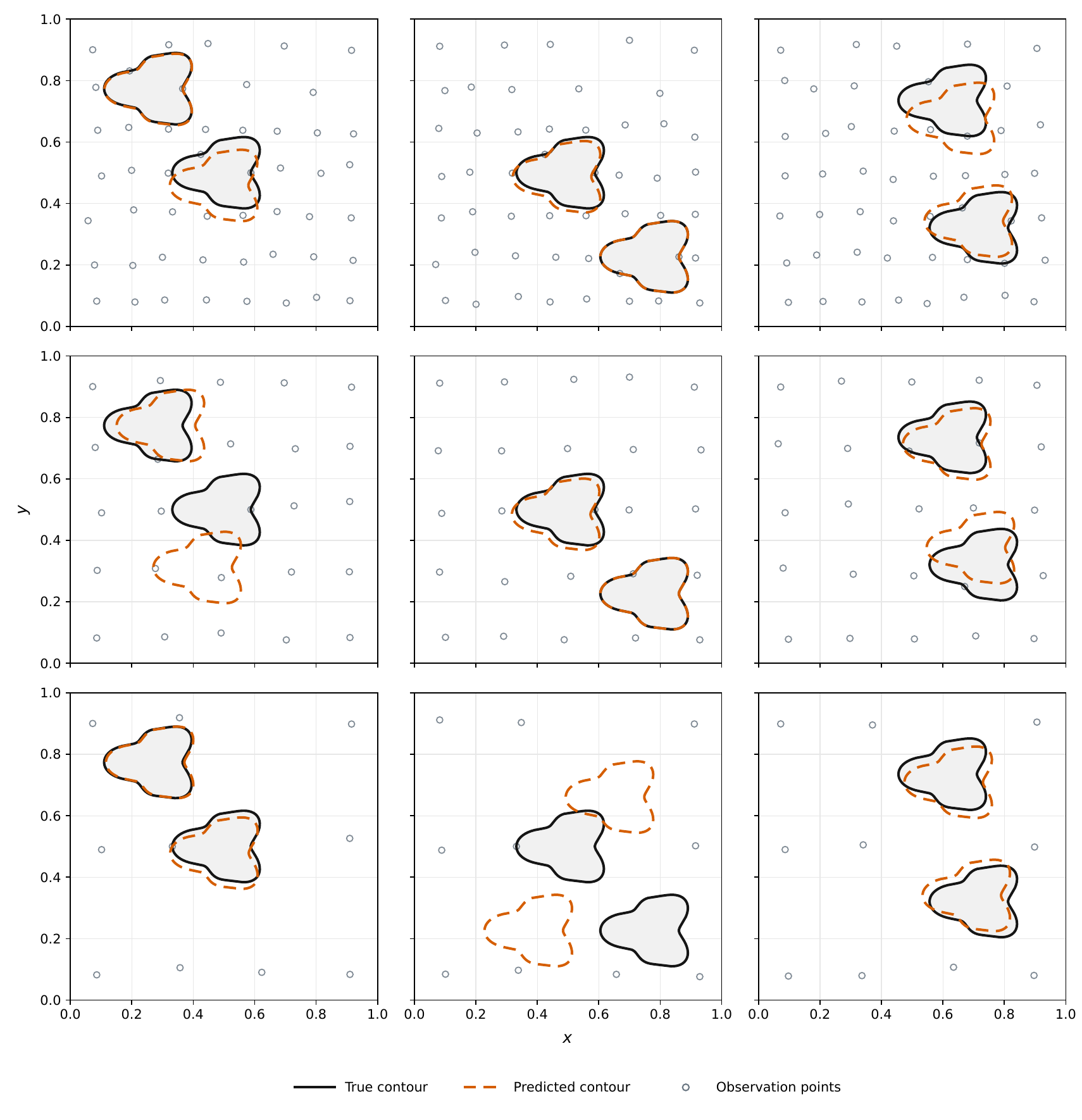}
    \caption{Reconstruction of some example inclusions with the training shape.
    Rows: 50, 25, and 10 noiseless observations, from top to bottom.}
    \label{fig:inverse-known-shape}
\end{figure*}

\begin{figure*}[t]
    \centering
    \includegraphics[width=\textwidth]{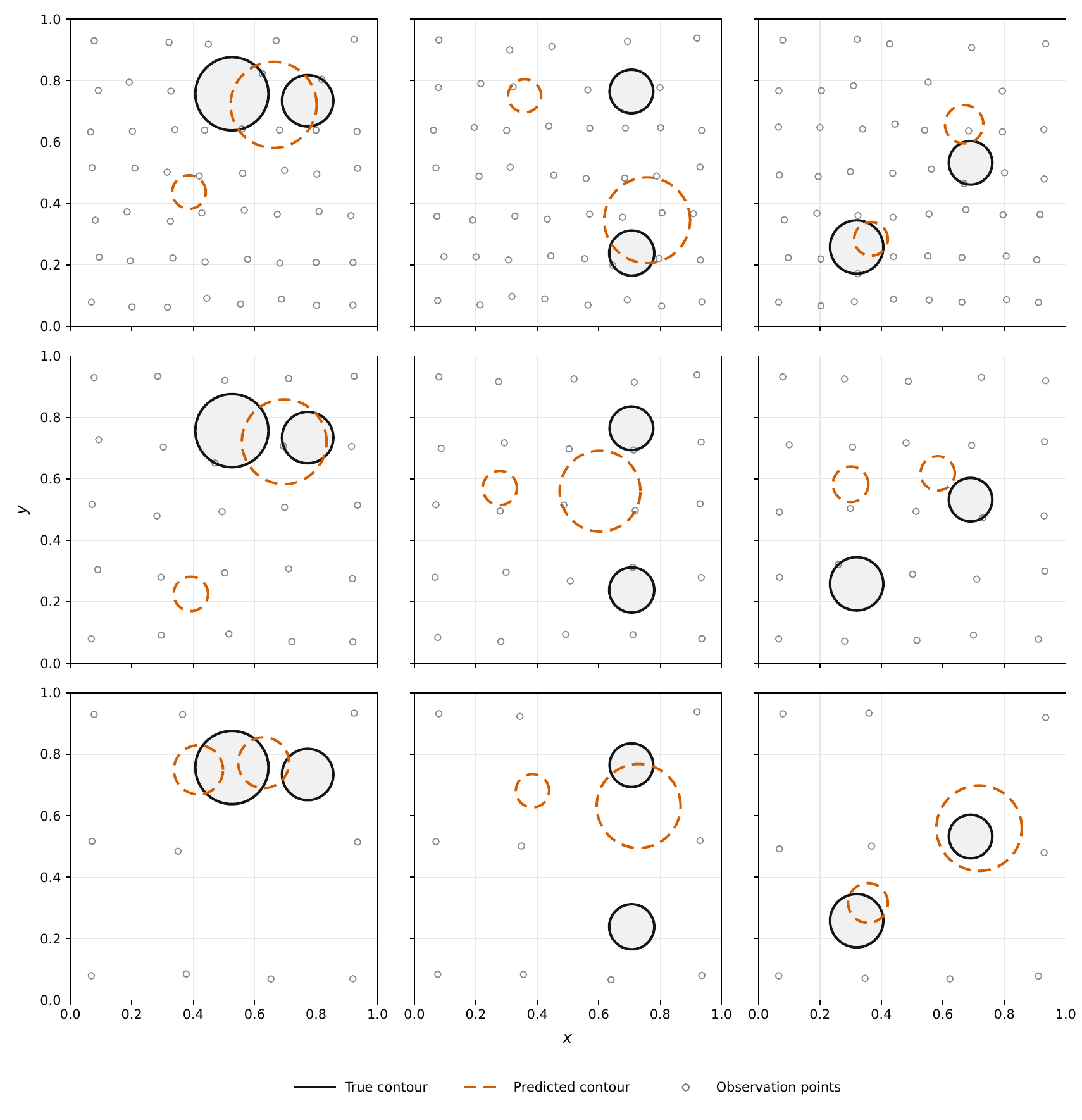}
    \caption{Reconstruction of some example inclusions with circle shape.
    Rows: 50, 25, and 10 noiseless observations, from top to bottom.}
    \label{fig:inverse-circle-shape}
\end{figure*}

\begin{figure*}[t]
    \centering
    \includegraphics[width=\textwidth]{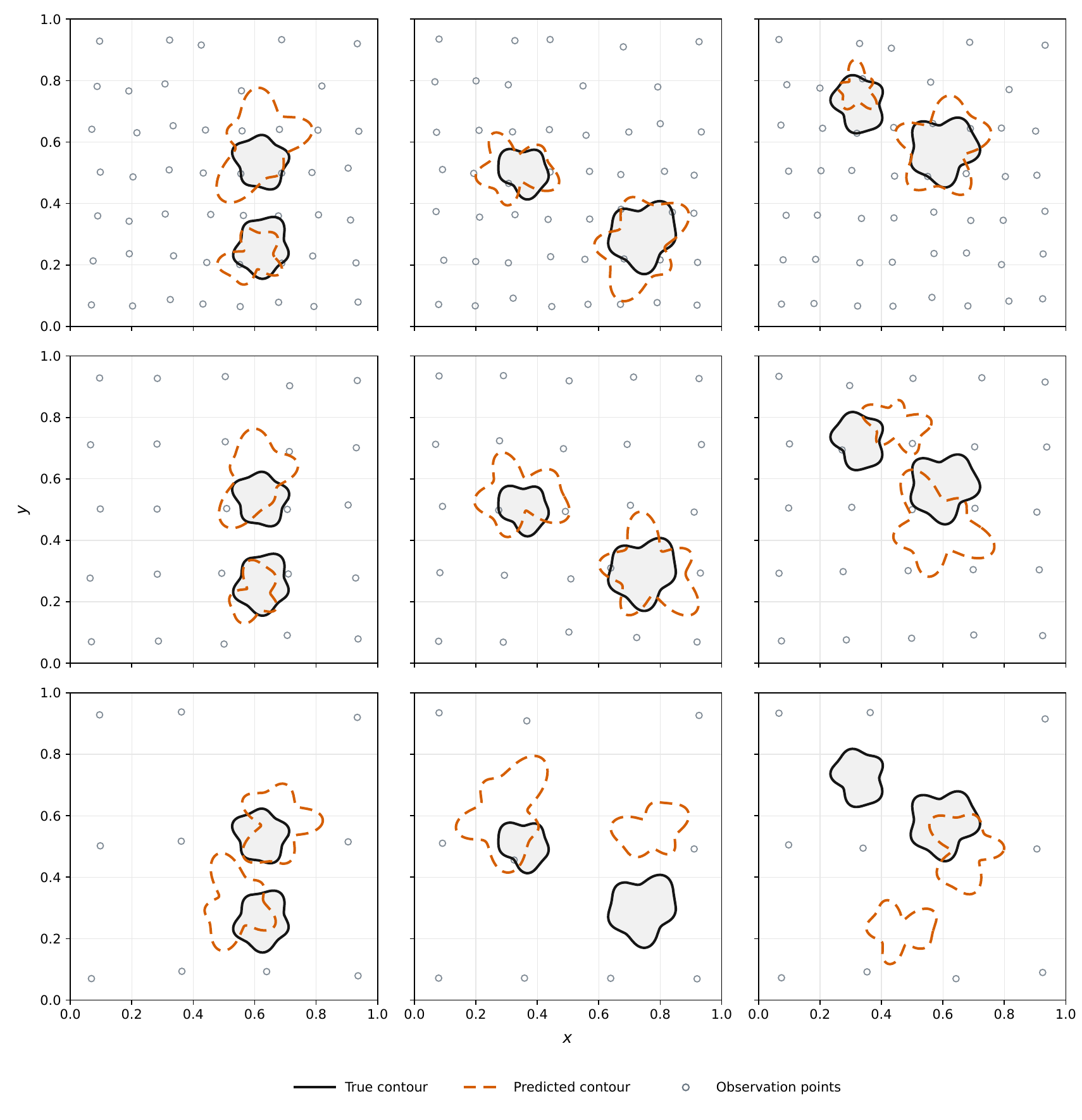}
    \caption{Reconstruction of some example inclusions of arbitrary shape.
    Rows: 50, 25, and 10 noiseless observations, from top to bottom.}
    \label{fig:inverse-random-shape}
\end{figure*}

\noindent The Fig.~\ref{fig:inverse-known-shape}, \ref{fig:inverse-circle-shape} and \ref{fig:inverse-random-shape} show several reconstruction examples for different geometrical configurations: two inclusions with the same contours as those used during training, two circular inclusions with varying radii, and two inclusions with randomly generated, yet smooth, contours.

\section*{Acknowledgments}

This work benefited from French state aid managed by the National Research Agency under France 2030 with the reference ``ANR-22-PESP-0005''.

This work was granted access to the HPC resources of IDRIS under the allocation 2025-AD011016881 made by GENCI.

\bibliographystyle{plain}
\bibliography{biblio}

\vfill

\end{document}